\pdfoutput=1
\documentclass[12pt]{article}

\usepackage[margin=1in]{geometry}
\usepackage{amsmath,amssymb}
\usepackage{graphicx}
\usepackage{booktabs}
\usepackage{multirow}
\usepackage{hyperref}
\usepackage{xcolor}
\usepackage{placeins}
\usepackage{tikz}
\usetikzlibrary{arrows.meta,positioning,calc,fit,backgrounds,decorations.pathreplacing,shapes.geometric}

\newcommand{\STFNOmean}{0.01248}
\newcommand{\STFNOci}{0.00111}
\newcommand{\STFNOparams}{39.9M}
\newcommand{\STFNOopparams}{39.8M}
\newcommand{\STFNOtrain}{4.1}
\newcommand{\STFNOinfer}{9.2}
\newcommand{\TTmean}{0.00817}
\newcommand{\TTci}{0.00087}
\newcommand{\TTparams}{981K}
\newcommand{\TTopparams}{724K}
\newcommand{\TTtrain}{6.9}
\newcommand{\TTinfer}{18.2}
\newcommand{\QTTthreemean}{0.01531}
\newcommand{\QTTthreeci}{0.00340}
\newcommand{\QTTthreeparams}{808K}
\newcommand{\QTTthreeopparams}{551K}
\newcommand{\QTTthreetrain}{11.0}
\newcommand{\QTTthreeinfer}{39.0}
\newcommand{\QTTfivemean}{0.01753}
\newcommand{\QTTfiveci}{0.00069}
\newcommand{\QTTfiveparams}{471K}
\newcommand{\QTTfiveopparams}{214K}
\newcommand{\QTTfivetrain}{17.3}
\newcommand{\QTTfiveinfer}{64.5}

\newcommand{\FNOmean}{0.01120}
\newcommand{\FNOci}{0.00124}
\newcommand{\FNOparams}{52.5M}
\newcommand{\FNOopparams}{52.4M}
\newcommand{\FNOtrain}{2.0}
\newcommand{\FNOinfer}{4.2}
\newcommand{\FNOTTmean}{0.00883}
\newcommand{\FNOTTci}{0.00071}
\newcommand{\FNOTTparams}{1.3M}
\newcommand{\FNOTTopparams}{564K}
\newcommand{\FNOTTtrain}{3.1}
\newcommand{\FNOTTinfer}{8.2}

\newcommand{\PersistMean}{0.0222}
\newcommand{\PersistV}{0.038}
\newcommand{\PersistP}{0.0002}
\newcommand{\HLnseeds}{5}

\newcommand{\TTvsSTFNOacc}{35\%}
\newcommand{\TTvsSTFNOcomp}{41$\times$}
\newcommand{\STFNOwThirtyTwoTrain}{15.4}
\newcommand{\STFNOwThirtyTwoInfer}{17.2}
\newcommand{\STFNOwThirtyTwoParams}{637.8M}

\newcommand{\DenseOpWthirtytwo}{637M}
\newcommand{\OtherWthirtytwo}{257K}

\title{Quantized Tensor-Train Compressed Neural Operators for\\3D Extended-Magnetohydrodynamics Simulation}
\author{Kevin Acosta$^{1,2}$, Yingheng Tang$^{2}$, Zhe Bai$^{2}$, Yang Liu$^{2,*}$\\[1ex]
  {\small $^{1}$University of Florida}\\
  {\small $^{2}$Lawrence Berkeley National Laboratory}\\[1ex]
  {\small $^{*}$Corresponding author: \href{mailto:liuyangzhuan@lbl.gov}{liuyangzhuan@lbl.gov}}}
\date{}

\begin{document}
\maketitle

\begin{abstract}
The sparsified time-dependent Fourier neural operator (STFNO) learns the time evolution of
coupled multi-field systems of partial differential equations, such as the extended-magnetohydrodynamics equations solved by
the fusion code NIMROD, with one small Fourier neural operator (FNO) block per governing
equation. For 3D data, the spectral weights of each block nevertheless dominate the model size,
because they grow with the cube of the number of Fourier modes and the square of the channel
width. We propose two models that compress the operator of each block with a quantized tensor-train (QTT) decomposition: STFNO-QTT, which applies the QTT to the spectral weights, and ST-NO-QTT, which replaces the Fourier-space operator by a real-space kernel represented as a QTT. We compare them with STFNO-TT, which applies the tensor-train (TT) decomposition used in existing tensorized FNOs to the spectral weights of each STFNO block. For one-step
prediction on a 3D NIMROD simulation, averaged over several random seeds and train/test splits,
STFNO-TT is the most accurate model: its test error is \TTvsSTFNOacc{} lower than that of the
best uncompressed STFNO with \TTvsSTFNOcomp{} fewer parameters. STFNO-QTT and ST-NO-QTT are up to 85 and about 400 times smaller than the uncompressed STFNO,
respectively, and remain more accurate than the trivial forecast of unchanged fields, at the
cost of a lower accuracy than STFNO-TT and a higher sensitivity to the random seed.
\end{abstract}


\section{Introduction}
\label{sec:intro}

Numerical simulation is indispensable in magnetic-confinement fusion research: it is used to
study plasma instabilities, interpret experiments, and design and control fusion devices.
Nonlinear extended magnetohydrodynamics (MHD) codes such as NIMROD~\cite{sovinec2004nimrod},
M3D-C1~\cite{jardin2008m3dc1} and JOREK~\cite{huysmans2007jorek,hoelzl2021jorek} model
macroscopic instabilities in tokamaks and other configurations, and gyrokinetic codes such as
GENE~\cite{goerler2011gene}, GTC~\cite{lin1998gtc} and XGC~\cite{ku2009xgc} resolve the
microturbulence that drives cross-field transport. These first-principles codes are computationally expensive: a high-fidelity, three-dimensional nonlinear run can take days on thousands of CPUs or GPUs of a leadership-class supercomputer, which limits their use in uncertainty quantification, design optimization and real-time control.

Scientific machine learning (SciML) surrogates are an attractive complement to these codes, because a trained surrogate predicts approximate solutions at a small fraction of the cost of the first-principles solver. Among the many approaches applied to fusion data, including physics-informed neural networks~\cite{raissi2019pinn,thun2026stellarator}, convolutional networks~\cite{dong2021gtc,bruncrona2025pedestal,ashourvan2026gkfieldflow}, autoencoders~\cite{luo2026w7x}, recurrent networks~\cite{kates2019disruption}, transformers~\cite{paischer2025gyroswin,vandewetering2026drift} and DeepONet~\cite{lu2021deeponet}, the Fourier neural operator (FNO)~\cite{li2021fno} is one of the most widely used. Inspired by pseudo-spectral methods, an FNO layer
transforms its input to Fourier space, multiplies a truncated set of low-frequency modes by a
learned complex weight tensor, and transforms back. The Fourier representation is well suited to fusion codes such as NIMROD and JOREK, which themselves expand the fields in Fourier series along the toroidal direction~\cite{schnack1984pseudospectral,sovinec2004nimrod}.

FNO surrogates have been built for experimental data from the MAST
tokamak~\cite{gopakumar2024plasma}, for extended-MHD and gyrokinetic simulations~\cite{rahman2024stfno}, for edge-plasma simulations from JOREK and STORM~\cite{carey2025edge}, for resistive MHD turbulence together
with a diffusion model~\cite{kacmaz2025mhd}, and for inertial-fusion burn
dynamics~\cite{shen2026icf}. FNOs have also served as coarse solvers in the Parareal time-parallelization of JOREK~\cite{pamela2025parareal}, have been equipped with physics-based uncertainty estimates~\cite{gopakumar2025calibrated}, and have been benchmarked for forecasting edge-localized-mode signals measured on DIII-D~\cite{samaddar2025elm}. A related Fourier transformer improved on FNO baselines for 3D linear gyrokinetic simulations~\cite{long2026stft}. FNOs whose spectral weights are factorized with a Canonical Polyadic (CP) decomposition have also been used as backbones of physics-informed models of 2D incompressible MHD~\cite{rosofsky2023mhd,kacmaz2025mhd}. 

The present work is motivated by one observation from this literature: most of these FNO surrogates are trained on 2D data, namely slab geometries, poloidal planes, 2D turbulence or 2D
diagnostic
arrays~\cite{rahman2024stfno,carey2025edge,pamela2025parareal,gopakumar2025calibrated,samaddar2025elm,kacmaz2025mhd}. The cost of an FNO grows rapidly with the number of dimensions. For example, Carey et al.\ leave the full 3D toroidal geometry to future work and identify problems with three or more dimensions as a key bottleneck for neural surrogates~\cite{carey2025edge}. In the 5D gyrokinetic benchmark of
GyroSwin~\cite{paischer2025gyroswin}, full five-dimensional FNO implementations were too expensive to train reliably, and the FNO baseline was applied only to the three spatial dimensions. When FNO surrogates are applied to 3D production data, the model size becomes the limiting factor, because it scales with the cube of the number of Fourier modes per axis and with the square of the channel width. The reduction of this model size is the subject of this paper.

Our earlier work~\cite{rahman2024stfno} reduced the model size for multi-field fusion codes by exploiting the structure of the governing equations. Production codes evolve a coupled system for several field variables, such as density, flow velocity, magnetic field and pressure. NIMROD, for example, advances these fields one equation at a time: each solve has a single physical field as its unknown, and the other fields enter only through values that are already known. The sparsified time-dependent FNO (STFNO) borrows this structure: instead of one dense FNO that maps all fields to all fields, it uses one smaller FNO block per equation, which takes as input only the fields that appear on the right-hand side of that equation. Over the many solver steps between two consecutive snapshots of the simulation, every field influences every other, so this sparsity is an approximation rather than an exact property of the dynamics. On 2D poloidal-plane data from NIMROD and GTC, STFNO nevertheless reduced the parameter count by up to a factor of two relative to a dense FNO without loss of accuracy~\cite{rahman2024stfno}. For the 3D NIMROD data studied here, however, this saving is not sufficient: with 32 channels per field and 16 modes per axis, the spectral weights of the four STFNO blocks still contain \DenseOpWthirtytwo{} real parameters (Table~\ref{tab:blocks}), so that STFNO in its current form is practical only with few modes and narrow channels.

Low-rank tensor decompositions are a natural means of reducing the size of FNO models. The tensorized FNO (TFNO)~\cite{kossaifi2023tfno} factorizes
the spectral weights of an FNO with Tucker, CP or tensor-train (TT) decompositions, and reports large parameter reductions on turbulent Navier--Stokes flows. Tensor structure has also been used to reduce the memory needed to train FNOs~\cite{loeschcke2025tensorgrad}, by compressing the gradients and optimizer states rather than the weights themselves. The quantized tensor
train (QTT)~\cite{oseledets2010approximation,khoromskij2011quantics} compresses further: it splits every axis into binary axes, one per bit of the index, before applying a TT, so that the storage grows only logarithmically with the axis length. Outside machine learning, quantized tensor
networks have become a compressed format for solving partial differential equations directly, in quantum-inspired solvers for
turbulent flows~\cite{gourianov2022turbulence,peddinti2024cfd} and for the Vlasov--Poisson and
Vlasov--Maxwell equations of plasma
kinetics~\cite{ye2022vlasovpoisson,ye2024vlasovmaxwell}. These results suggest that plasma fields, and the operators acting on them, admit compact quantized representations, which makes TT and QTT natural candidates for compressing FNO models for high-dimensional fusion data.

In this paper, we combine the two ideas: we retain the equation-based block structure of STFNO and compress the operator of each block with a tensor decomposition. A TT decomposition of the spectral weights, as in TFNO~\cite{kossaifi2023tfno}, carries over directly to the STFNO blocks and gives the model STFNO-TT. Our main proposals are two models based on the QTT format, which to our knowledge has not previously been used to compress a Fourier neural operator. We evaluate the resulting models on a 3D nonlinear two-fluid NIMROD simulation. The contributions of this paper are as follows.
\begin{enumerate}
  \item \textbf{STFNO-QTT.} We compress the spectral weights of each STFNO block with a QTT, applied either to the mode axes only or to both the mode and the channel axes (Section~\ref{sec:stfno-tt}).
  \item \textbf{ST-NO-QTT.} We replace the FFT-based layer of each block by a real-space linear
    operator on the full grid, whose 8-way kernel would hold $\sim\!10^{14}$ entries per block if
    stored densely, and represent that kernel as a QTT with 46--48 binary cores, which makes it
    trainable with tens of thousands of parameters per block (Section~\ref{sec:stno}).
  \item \textbf{Comprehensive comparison with STFNO-TT and baselines.} We compare the two QTT models with STFNO-TT, the uncompressed STFNO, a dense FNO and its TFNO-style TT counterpart (Section~\ref{sec:baselines}) in accuracy, model size and run time, and we study how the accuracy depends on the rank, the number of modes and the channel width. Every selected configuration is repeated over several random seeds and train/test splits.
\end{enumerate}

Compared with the uncompressed STFNO, STFNO-TT reaches the same test error with about $330\times$ fewer parameters, or a \TTvsSTFNOacc{} lower error with \TTvsSTFNOcomp{} fewer parameters. STFNO-QTT and the real-space ST-NO-QTT are smaller still, with up to $85\times$ and about $400\times$ fewer parameters than the uncompressed STFNO, respectively. Both remain more accurate than the trivial forecast in which the fields do not change between snapshots, although they are less accurate than STFNO-TT.

The rest of the paper is organized as follows. Section~\ref{sec:background} describes the NIMROD
application and dataset, summarizes STFNO and introduces the TT and QTT formats.
Section~\ref{sec:method} presents STFNO-TT, STFNO-QTT, ST-NO-QTT and the baselines.
Section~\ref{sec:setup} describes the experimental setup, Section~\ref{sec:results} reports and
discusses the results, and Section~\ref{sec:conclusion} concludes.

\section{Background}
\label{sec:background}

\subsection{Application: extended-MHD simulation with NIMROD}
\label{sec:nimrod-physics}

Magnetic-confinement fusion devices such as tokamaks confine a hot plasma with strong magnetic
fields. Macroscopic instabilities of the plasma can expel heat and
particles onto the wall, as edge-localized modes do near the plasma edge, or end the discharge
altogether in a disruption. Predicting their nonlinear evolution is a central task of fusion
simulation, and NIMROD~\cite{sovinec2004nimrod} solves the time-dependent extended
magnetohydrodynamic (MHD) equations to model them. In toroidal geometry it represents the
fields with high-order finite elements in the poloidal plane, with coordinates $(R,Z)$ (major
radius and height), and with a Fourier series in the toroidal angle $\phi$. Its mixed semi-implicit/implicit leapfrog scheme advances the flow at
times staggered from those of the other fields and solves the governing equations one at a
time~\cite{sovinec2010twofluid}, a structure that STFNO mirrors (Section~\ref{sec:stfno}). Each
field is split into a steady equilibrium part and a perturbation; as
in~\cite{rahman2024stfno}, all surrogates in this paper take and predict only the perturbations.

\textbf{Physical model.} The simulation uses a two-fluid extended-MHD model with first-order
finite-Larmor-radius effects and two ion species, deuterium and carbon, which share
one temperature~\cite{king2016pedestal}. We use the subscripts $d$, $c$ and $e$ for deuterium,
carbon and electrons, and the subscript $\mathrm{ion}$ for the two ion species together. The
evolved fields are the center-of-mass flow velocity $\mathbf v$, the magnetic field $\mathbf B$,
the ion number densities $n_d$ and $n_c$, and the ion and electron temperatures $T_{\mathrm{ion}}$
and $T_e$ (in energy units). The electron density follows from quasineutrality,
$n_e=n_d+Z_cn_c$, where $Z_c$ is the charge number of carbon. With the total ion density
$n_{\mathrm{ion}}=n_d+n_c$, the ion and electron pressures are
$p_{\mathrm{ion}}=n_{\mathrm{ion}}T_{\mathrm{ion}}$ and $p_e=n_eT_e$, and the total pressure is
$p=p_{\mathrm{ion}}+p_e$. With $t$ denoting time, the fields evolve according to
\begin{align}
  \partial_t n_\alpha + \nabla\!\cdot(n_\alpha\mathbf v) &= \nabla\!\cdot(D\nabla n_\alpha)
    - \nabla\!\cdot\!\Big(\frac{D_h}{R^2}\,\frac{\partial^2}{\partial\phi^2}\nabla n_\alpha\Big),
    \qquad \alpha=d,c,
    \label{eq:continuity}\displaybreak[0]\\
  \rho\big(\partial_t\mathbf v + \mathbf v\!\cdot\!\nabla\mathbf v\big) &= \mathbf J\times\mathbf B - \nabla p - \nabla\!\cdot\Pi,
    \label{eq:momentum}\displaybreak[0]\\
  \partial_t\mathbf B &= -\nabla\times\mathbf E,
    \label{eq:induction}\\
  \mathbf E &= -\mathbf v\times\mathbf B + \eta\mathbf J
    + \frac{1}{e\,n_e}\big(\mathbf J\times\mathbf B - \nabla p_e - \nabla\!\cdot\Pi_e\big),
    \nonumber\displaybreak[0]\\
  \frac{n_\alpha}{\gamma-1}\big(\partial_t T_\alpha + \mathbf v_\alpha\!\cdot\!\nabla T_\alpha\big)
    &= -p_\alpha\nabla\!\cdot\mathbf v_\alpha - \nabla\!\cdot\mathbf q_\alpha,
    \qquad \alpha=\mathrm{ion},e,
    \label{eq:energy}
\end{align}
where $\rho$ is the total mass density of the three species, $\mathbf E$ is the electric field,
$\mathbf J=\nabla\times\mathbf B/\mu_0$ is the current density, $\mu_0$ is the vacuum
permeability, $e$ is the elementary charge and $\gamma$ is the adiabatic index. The ions move with
the flow, $\mathbf v_{\mathrm{ion}}\simeq\mathbf v$, and the electrons with
$\mathbf v_e=\mathbf v-\mathbf J/(e\,n_e)$. The ion and electron stress tensors $\Pi$ and $\Pi_e$
include parallel, perpendicular and gyroviscous parts, $\eta$ is a Spitzer resistivity that
depends on density and temperature, and the heat fluxes $\mathbf q_\alpha$ are strongly
anisotropic, carrying heat much faster along $\mathbf B$ than across it~\cite{king2016pedestal}.
No heating sources are included. The two terms on the right-hand side of~\eqref{eq:continuity},
with diffusivity $D$ and hyper-diffusivity $D_h$, are added for numerical reasons. The second
contains a second derivative in $\phi$, so its damping grows with the square of the toroidal
mode number; it helps keep the electrostatic turbulence that can arise in extended-MHD models
numerically resolved.

The design of STFNO rests on which fields enter the right-hand side of each equation. The
densities depend only on themselves and on $\mathbf v$. The flow depends on every field: on the
densities through $\rho$ and $p$, on the temperatures through $p$, and on $\mathbf B$ through
$\mathbf J\times\mathbf B$. The temperatures, and hence $p$, also depend on every field, with
$\mathbf B$ entering through the anisotropic heat flux and the electron flow. The magnetic field
depends on $\mathbf v$ and $\mathbf B$ through the ideal-MHD term $\mathbf v\times\mathbf B$,
which dominates, and more weakly on $n_e$, $p_e$ and $T_e$ through the Hall, electron-pressure
and resistive terms. These are direct dependencies, which determine the instantaneous rate of change of each field.
Over a finite time they combine into indirect dependencies: the magnetic field, for example,
changes the flow through $\mathbf J\times\mathbf B$, and the flow in turn changes the densities, so
that the densities at a later time also depend on the magnetic field. STFNO builds only the
direct dependencies into the network. For the interval between two snapshots this is an
approximation, whose accuracy we discuss in Section~\ref{sec:stfno}.

\begin{figure}[htbp]
  \centering
  \includegraphics[width=\textwidth]{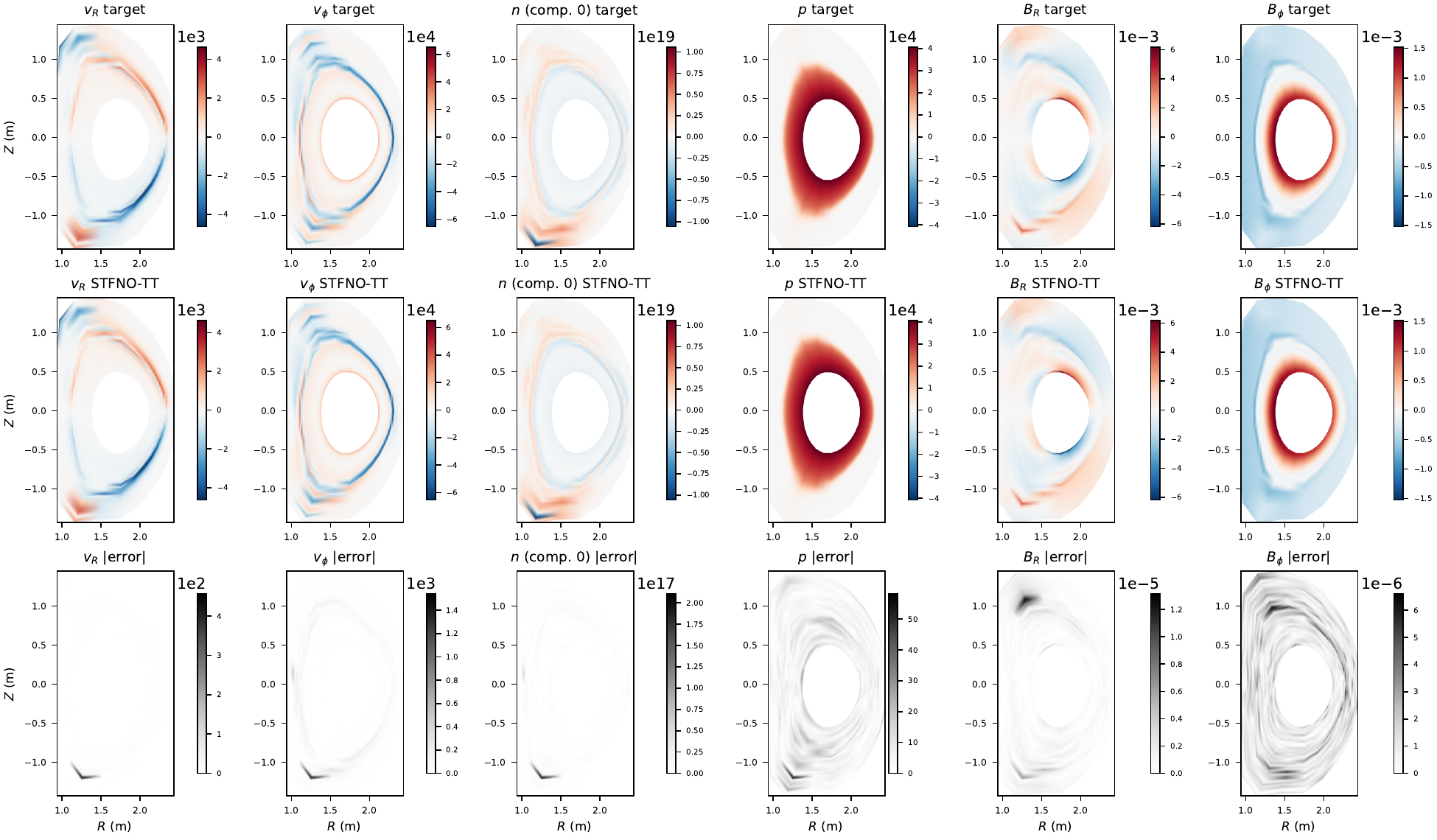}
  \caption{Poloidal cross-section ($\phi=0$) of six of the ten NIMROD fields on the $32^3$ training
  grid (perturbed quantities, physical units). Top: target fields at snapshot $k{+}1$ for a test
  pair. Middle: one-step prediction of STFNO-TT at its selected configuration
  (Table~\ref{tab:main}; this test pair has the median error of that model, a relative $L_2$ error
  of 0.008). Bottom: absolute error. The domain is
  the shaped edge region between an inner surface and the outer boundary; the central hole is not
  part of the grid.}
  \label{fig:fields}
\end{figure}

\begin{figure}[htbp]
  \centering
  \newcommand{\fieldpanel}[4]{\includegraphics[trim=#1 #2 #3 #4,clip]{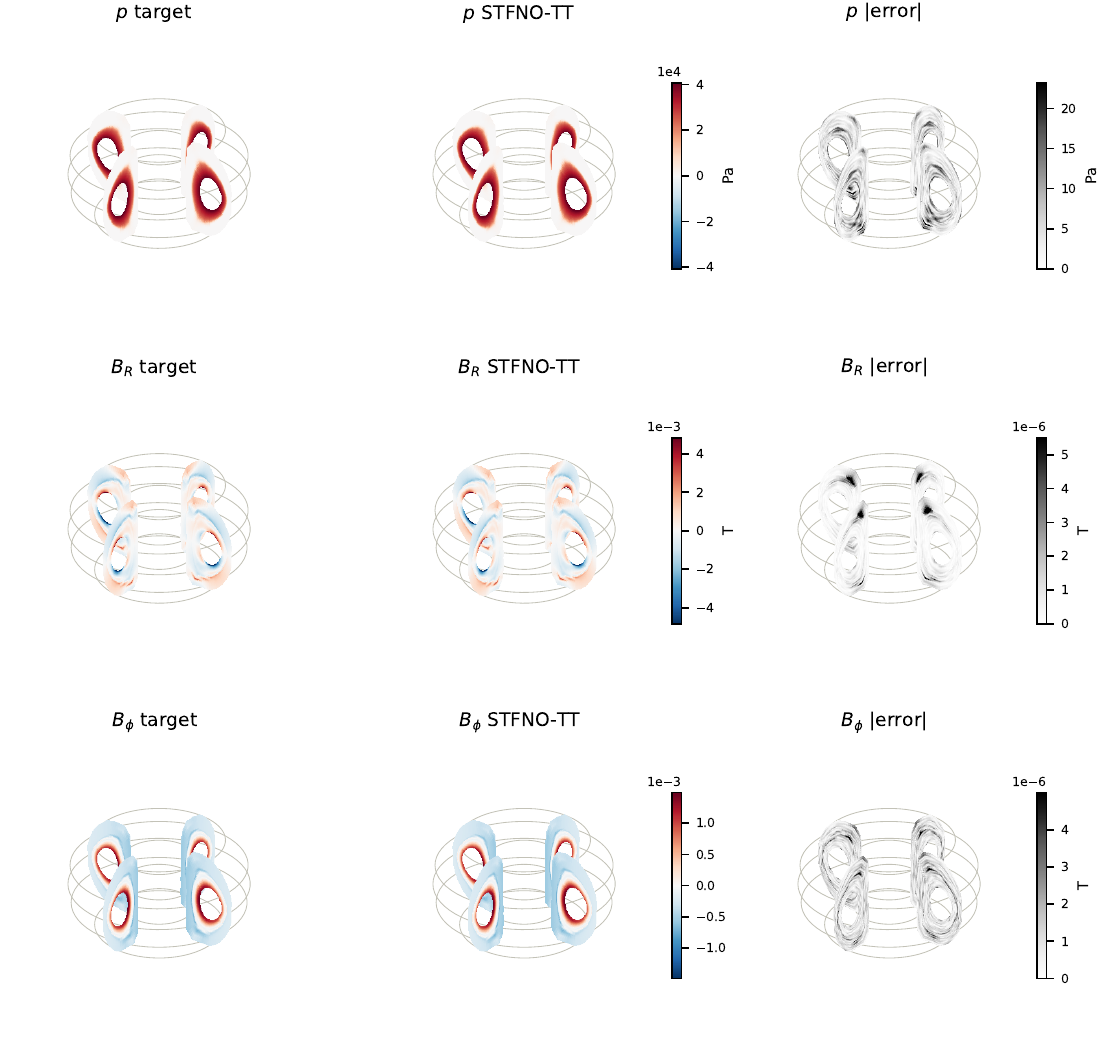}}%
  \renewcommand{\arraystretch}{0}%
  \resizebox{0.85\textwidth}{!}{%
  \begin{tabular}{@{}c@{\hspace{3pt}}c@{\hspace{3pt}}c@{}}
    \fieldpanel{28}{364.5}{405.1}{0}   & \fieldpanel{203}{364.5}{173.1}{0}   & \fieldpanel{378}{364.5}{0}{0} \\[2pt]
    \fieldpanel{28}{194}{405.1}{170}   & \fieldpanel{203}{194}{173.1}{170}   & \fieldpanel{378}{194}{0}{170} \\[2pt]
    \fieldpanel{28}{23.5}{405.1}{340.5} & \fieldpanel{203}{23.5}{173.1}{340.5} & \fieldpanel{378}{23.5}{0}{340.5}
  \end{tabular}}
  \caption{The test pair of Figure~\ref{fig:fields} in 3D: the pressure $p$ and the components $B_R$ and
  $B_\phi$ of the magnetic field on four poloidal
  planes ($\phi\approx0,\pi/2,\pi,3\pi/2$). Left: target. Middle: STFNO-TT prediction. Right:
  absolute error.}
  \label{fig:fields3d}
\end{figure}

\textbf{Dataset.} We use the nonlinear NIMROD simulation of
our earlier study~\cite{rahman2024stfno}, which extends NIMROD modeling of the quiescent H-mode (QH-mode)
regime of the DIII-D tokamak, an ELM-free regime in which a saturated edge harmonic oscillation
regulates the edge~\cite{king2017qh,pankin2020eho}. The FNO model developed there used only the poloidal plane
$\phi=0$; here we use the full 3D fields. The run discretizes the poloidal plane with
$96\times256$ bi-quartic finite elements and the toroidal angle with 22 Fourier modes. On 11 CPU
nodes of NERSC Perlmutter, each time step of $5\times10^{-9}$\,s takes about 7\,s of wall-clock
time. The perturbed fields are stored every 200 steps, i.e., every $1\,\mu$s of simulated time
or about 23 minutes of computation, giving 259 snapshots. The
core of the poloidal cross-section is not part of the simulation domain, so the fields are
evaluated on a structured $(s,\theta,\phi)$ grid, in which the radial coordinate $s$ runs from 0
on the inner boundary to 1 on the outer boundary of the shaped edge region
(Figures~\ref{fig:fields} and~\ref{fig:fields3d}), $\theta$ is the poloidal angle and $\phi$
covers all toroidal angles; this grid is down-sampled to $32^3$ points. Each
snapshot holds 10 scalar channels: the three components of $\mathbf v$, the number densities of
the three species (electrons, deuterium and carbon), the pressure $p$ and the three components
of $\mathbf B$. We write $u_k$ for these 10 fields at snapshot $k$. The learning task is one-step
prediction: given $u_k$, predict $u_{k+1}$, the fields 200 NIMROD steps later.
Our earlier study~\cite{rahman2024stfno} also considered other setups, such as autoregressive prediction; here
we consider only one-step prediction, in order to focus on the reduction of the model size.

\subsection{Sparsified time-dependent FNO (STFNO)}
\label{sec:stfno}

\textbf{Fourier layer.} An FNO~\cite{li2021fno} lifts the input fields pointwise to a number of
hidden channels, applies one or more Fourier layers and projects the result pointwise to the
output fields. A Fourier layer maps a hidden state $h_{\mathrm{in}}$ with $C_{\mathrm{in}}$
channels on a uniform grid to a hidden state $h_{\mathrm{out}}$ with $C_{\mathrm{out}}$ channels.
Its core is a spectral convolution $\mathcal K$: a fast Fourier transform (FFT) over the spatial
axes, a learned linear map between channels at each low-frequency mode, and an inverse
FFT,
\begin{equation}
  (\mathcal K h_{\mathrm{in}})_{c'} = \mathrm{FFT}^{-1}\Big[\sum_{c=1}^{C_{\mathrm{in}}} A[c,c',\mathbf k]\,
    \big(\mathrm{FFT}\,h_{\mathrm{in}}\big)_c(\mathbf k)\Big],\qquad c'=1,\dots,C_{\mathrm{out}}.
  \label{eq:spectral}
\end{equation}
Here $c$ and $c'$ index the input and output channels, $\mathbf k$ is the vector of mode indices
(one per spatial axis), and $A$ is the complex spectral weight tensor. $A$ is defined only on the
$M$ lowest-frequency modes of each axis, and all other modes are set to zero. With
$C_{\mathrm{in}}C_{\mathrm{out}}$ complex weights per mode, $A$ has
$C_{\mathrm{in}}C_{\mathrm{out}}M^2$ entries for 2D data and $C_{\mathrm{in}}C_{\mathrm{out}}M^3$ for
3D data, and it dominates the parameter count of an FNO. Its size grows quadratically with the
number of channels, and moving from 2D to 3D data multiplies it by $M$.

\textbf{Sparsification.} Consider a system of fields $f_1,f_2,\dots$, each evolving as
$\partial_t f_j=\mathcal N_j$, where the operator $\mathcal N_j$ involves only spatial derivatives
and acts on a subset $S_j$ of the fields, those that appear on the right-hand side of the equation
for $f_j$. A dense FNO surrogate of one time step lifts all fields together, so its spectral
weights couple every input field to every output field, including pairs that do not interact directly in the equations. STFNO~\cite{rahman2024stfno} instead groups the output fields by governing equation
(e.g., the three components of $\mathbf v$ form one group) and gives each group its own FNO
operator, which we call a block. A block reads only the fields on the right-hand side of its
group's equation and predicts the fields of the group at the next snapshot; couplings that are
weak in practice can be left out as well. We write $\mathcal F_{a\to b}$ for a block with $a$ input
fields and $b$ output fields. The network thus follows the equation-by-equation structure that
the solver uses to advance the fields.

\textbf{Accuracy of the sparsification.} The sets $S_j$ describe the instantaneous rate of change
of each field exactly, but not its change over the time $\Delta t$ between two snapshots, which
spans many solver steps. Over this interval, the fields outside $S_j$ also influence $f_j$,
through the fields in $S_j$. A Taylor expansion in $\Delta t$ shows that they enter only at second
order:
\begin{equation}
  f_j(t+\Delta t) = f_j(t) + \Delta t\,\mathcal N_j
    + \frac{\Delta t^2}{2}\sum_{i\in S_j}\frac{\partial\mathcal N_j}{\partial f_i}\,\mathcal N_i
    + O(\Delta t^3),
  \label{eq:taylor}
\end{equation}
where $\partial\mathcal N_j/\partial f_i$ denotes the derivative of $\mathcal N_j$ with respect to
$f_i$, and all terms on the right-hand side are evaluated at time $t$. The first-order term
depends only on the fields in $S_j$, whereas the second-order term also depends on the fields that
enter the equations of the fields in $S_j$. A block that reads only the fields in $S_j$ therefore
neglects dependencies that first appear at second order in $\Delta t$, which are presumably small when the
fields change little between snapshots. For our dataset, the relative change of the fields
between consecutive snapshots is only \PersistMean{} (Section~\ref{sec:baselines}). In practice,
the approximation costs little accuracy. 

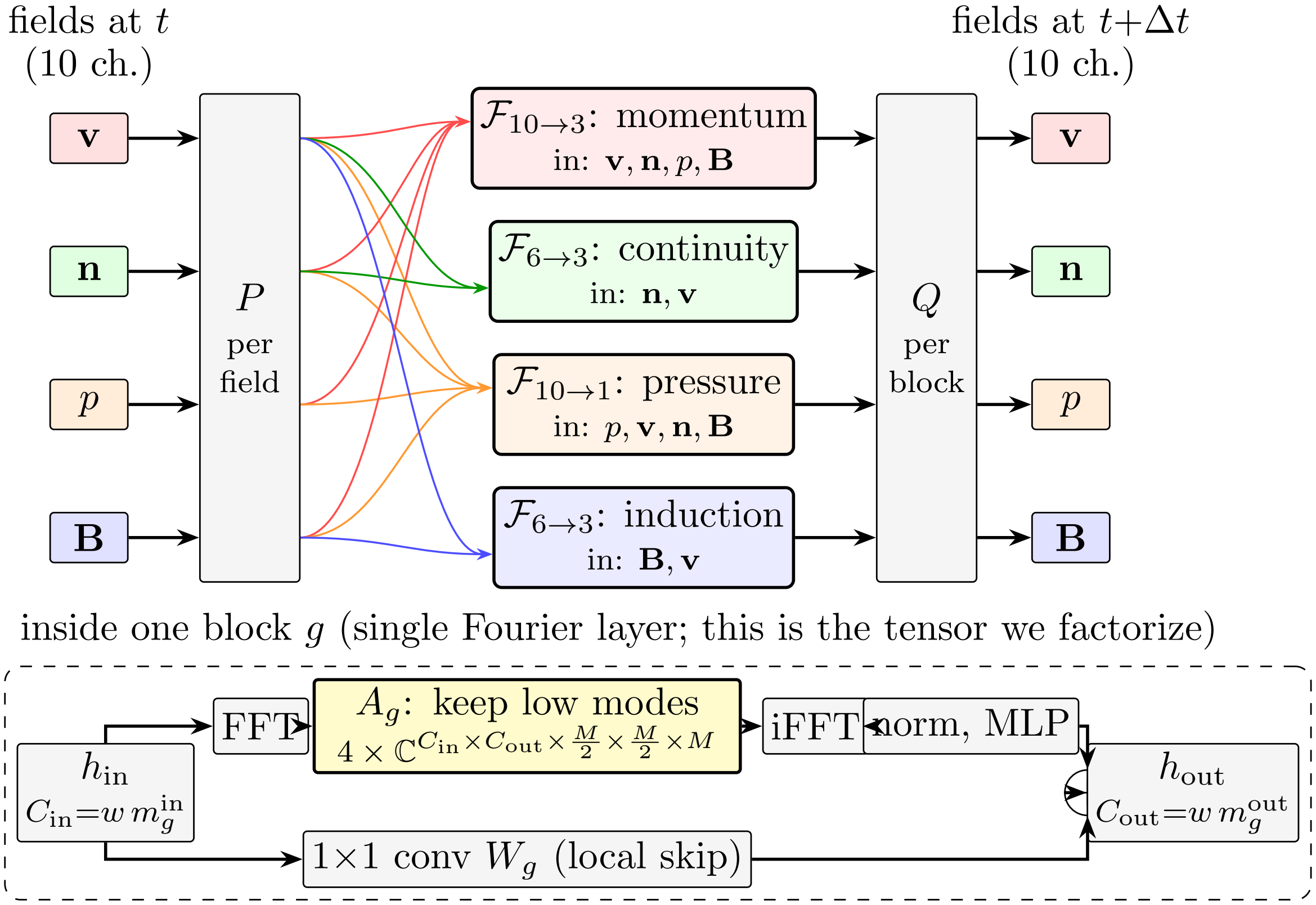
\begin{figure}[htbp]
  \centering
  \resizebox{0.95\textwidth}{!}{\begin{tikzpicture}[
    font=\footnotesize,
    fld/.style={draw, rounded corners=1pt, minimum width=7mm, minimum height=4.5mm, inner sep=1pt},
    blk/.style={draw, thick, rounded corners=2pt, fill=#1, minimum width=27mm, minimum height=9mm, align=center, inner sep=2pt},
    op/.style={draw, rounded corners=1pt, fill=gray!8, minimum height=5mm, inner sep=2pt, align=center},
    arr/.style={-{Stealth[length=2mm]}, thick},
    dep/.style={-{Stealth[length=1.4mm]}, draw=#1, line width=0.5pt},
  ]
  \node[fld, fill=red!12]    (vin) at (0, 1.8)  {$\mathbf v$};
  \node[fld, fill=green!12]  (nin) at (0, 0.6)  {$\mathbf n$};
  \node[fld, fill=orange!15] (pin) at (0,-0.6)  {$p$};
  \node[fld, fill=blue!12]   (bin) at (0,-1.8)  {$\mathbf B$};
  \node[above=1mm of vin, align=center] {fields at $t$\\[-1pt](10 ch.)};
  \node[op, minimum width=9mm, minimum height=44mm] (lift) at (1.45,0) {$P$\\[-1pt]{\scriptsize per}\\[-2pt]{\scriptsize field}};
  \foreach \f in {vin,nin,pin,bin} \draw[arr] (\f) -- (\f -| lift.west);
  \node[blk=red!8]    (Bv) at (5.0, 1.8)  {$\mathcal F_{10\to3}$: momentum\\[-1pt]{\scriptsize in: $\mathbf v,\mathbf n,p,\mathbf B$}};
  \node[blk=green!8]  (Bn) at (5.0, 0.6)  {$\mathcal F_{6\to3}$: continuity\\[-1pt]{\scriptsize in: $\mathbf n,\mathbf v$}};
  \node[blk=orange!10](Bp) at (5.0,-0.6)  {$\mathcal F_{10\to1}$: pressure\\[-1pt]{\scriptsize in: $p,\mathbf v,\mathbf n,\mathbf B$}};
  \node[blk=blue!8]   (Bb) at (5.0,-1.8)  {$\mathcal F_{6\to3}$: induction\\[-1pt]{\scriptsize in: $\mathbf B,\mathbf v$}};
  \coordinate (L) at ($(lift.east)+(0.0,0)$);
  \foreach \y/\c in {1.8/red,0.6/green!60!black,-0.6/orange,-1.8/blue} {
     \coordinate (s\y) at (1.9,\y);
  }
  \foreach \src in {1.8,0.6,-0.6,-1.8} {
     \draw[dep=red!70]    (1.9,\src) .. controls (2.7,\src) and (2.9,1.95) .. ($(Bv.west)+(0,0.15)$);
     \draw[dep=orange!80] (1.9,\src) .. controls (2.7,\src) and (2.9,-0.45) .. ($(Bp.west)+(0,0.15)$);
  }
  \foreach \src in {1.8,0.6} \draw[dep=green!60!black] (1.9,\src) .. controls (2.7,\src) and (2.9,0.45) .. ($(Bn.west)+(0,-0.15)$);
  \foreach \src in {1.8,-1.8} \draw[dep=blue!70] (1.9,\src) .. controls (2.7,\src) and (2.9,-1.95) .. ($(Bb.west)+(0,-0.15)$);
  \foreach \y in {1.8,0.6,-0.6,-1.8} \draw[thick] (lift.east |- 0,\y) -- (1.9,\y);
  \node[op, minimum width=9mm, minimum height=44mm] (proj) at (7.55,0) {$Q$\\[-1pt]{\scriptsize per}\\[-2pt]{\scriptsize block}};
  \foreach \b in {Bv,Bn,Bp,Bb} \draw[arr] (\b) -- (\b -| proj.west);
  \node[fld, fill=red!12]    (vout) at (8.85, 1.8)  {$\mathbf v$};
  \node[fld, fill=green!12]  (nout) at (8.85, 0.6)  {$\mathbf n$};
  \node[fld, fill=orange!15] (pout) at (8.85,-0.6)  {$p$};
  \node[fld, fill=blue!12]   (bout) at (8.85,-1.8)  {$\mathbf B$};
  \node[above=1mm of vout, align=center] {fields at $t{+}\Delta t$\\[-1pt](10 ch.)};
  \foreach \f in {vout,nout,pout,bout} \draw[arr] (\f -| proj.east) -- (\f);
  \begin{scope}[shift={(0,-4.1)}]
    \node[op] (in)  at (0.15,0)  {$h_{\mathrm{in}}$\\[-1pt]{\scriptsize $C_{\mathrm{in}}{=}w\,m_g^{\mathrm{in}}$}};
    \node[op] (fft) at (1.55,0.6) {FFT};
    \node[op, fill=yellow!25, thick, text width=37mm] (R) at (3.95,0.6) {\centering $A_g$: keep low modes\\[-1pt]{\scriptsize $4\times\mathbb C^{C_{\mathrm{in}}\times C_{\mathrm{out}}\times\frac{M}{2}\times\frac{M}{2}\times M}$}\par};
    \node[op] (ifft) at (6.55,0.6) {iFFT};
    \node[op] (mlp) at (7.95,0.6) {norm, MLP};
    \node[circle, draw, inner sep=0.5pt] (plus) at (9.0,0) {$+$};
    \node[op] (out) at (9.95,0) {$h_{\mathrm{out}}$\\[-1pt]{\scriptsize $C_{\mathrm{out}}{=}w\,m_g^{\mathrm{out}}$}};
    \node[op] (W)  at (3.95,-0.6) {$1{\times}1$ conv $W_g$ (local skip)};
    \draw[arr] (in) |- (fft); \draw[arr] (fft) -- (R); \draw[arr] (R) -- (ifft); \draw[arr] (ifft) -- (mlp);
    \draw[arr] (mlp) -| (plus); \draw[arr] (in) |- (W); \draw[arr] (W) -| (plus); \draw[arr] (plus) -- (out);
    \node[draw, dashed, rounded corners, fit=(in)(fft)(R)(ifft)(W)(mlp)(plus)(out), inner sep=3pt] (zoom) {};
    \node[anchor=south west, font=\footnotesize] at (zoom.north west) {inside one block $g$ (single Fourier layer; this is the tensor we factorize)};
  \end{scope}
\end{tikzpicture}}
  \caption{STFNO for the NIMROD system (schematic, redrawn and adapted
  from~\cite{rahman2024stfno}). Each field is lifted to a number of hidden channels by the
  map $P$; each block receives only the fields its equation depends on (coloured wiring)
  and predicts that equation's fields, which are projected back by the map $Q$. Bottom: a single
  block $g$. Its spectral weight tensor $A_g$ (yellow) holds almost all parameters and is the
  tensor we factorize. The symbols are defined in the text.}
  \label{fig:arch}
\end{figure}

\textbf{STFNO for the 3D NIMROD data.} For the 10 channels of our dataset, the dependencies of
Section~\ref{sec:nimrod-physics} give four blocks (Figure~\ref{fig:arch}): momentum
$\mathcal F_{10\to3}$, which predicts $\mathbf v$ from all fields; continuity
$\mathcal F_{6\to3}$, which predicts the three densities from themselves and $\mathbf v$;
pressure $\mathcal F_{10\to1}$, which predicts $p$ from all fields; and induction
$\mathcal F_{6\to3}$, which predicts $\mathbf B$ from $\mathbf B$ and $\mathbf v$. Because the
dataset contains the pressure rather than the two temperatures, the pressure block takes the place
of the two energy equations~\eqref{eq:energy}. The induction block keeps the dominant ideal-MHD
coupling and leaves out the weaker dependence of~\eqref{eq:induction} on the electron density,
pressure and temperature; this is the only coupling
of~\eqref{eq:continuity}--\eqref{eq:energy} that the blocks drop. The 2D design
of~\cite{rahman2024stfno} used a different set of channels (two ion densities and two
temperatures) and also dropped the density from the momentum and temperature blocks and the
magnetic field from the ion-temperature block. Our blocks keep these couplings, so the
sparsification saves less here than in 2D, as quantified below.

\textbf{Block structure and size.} We number the blocks by $g=1,\dots,4$ and write
$m_g^{\mathrm{in}}$ and $m_g^{\mathrm{out}}$ for the numbers of input and output fields of block
$g$. Each field is lifted to $w$ hidden channels by a pointwise linear map $P$; we call $w$ the
width. Block $g$ therefore receives $C_{\mathrm{in}}=w\,m_g^{\mathrm{in}}$ channels and returns
$C_{\mathrm{out}}=w\,m_g^{\mathrm{out}}$, which a pointwise projection $Q$ maps back to its
$m_g^{\mathrm{out}}$ fields. Every block is a single Fourier layer with FFTs over the three
spatial axes: the spectral convolution~\eqref{eq:spectral}, here denoted $\mathcal K_g$ with
weight tensor $A_g$, followed by a normalization and a channel-wise multilayer perceptron (MLP),
plus a pointwise linear skip connection $W_g$ (a $1\times1$ convolution),
\begin{equation}
  h_{\mathrm{out}}=\mathrm{MLP}\big(\mathrm{norm}(\mathcal K_g h_{\mathrm{in}})\big)+W_gh_{\mathrm{in}}.
  \label{eq:block}
\end{equation}
As in the reference FNO implementation, $A_g$ is stored as four complex ``corner'' tensors, one
for each sign combination of the frequencies along the first two axes (the real FFT already
halves the third), each of shape
\begin{equation}
  C_{\mathrm{in}}\times C_{\mathrm{out}}\times \tfrac{M}{2}\times\tfrac{M}{2}\times M ,
  \label{eq:corner}
\end{equation}
so that $M$ modes are kept per axis and $M^3$ in total. We denote the three mode axes of a corner
tensor by $k_x$, $k_y$ and $k_z$. Counting real and imaginary parts separately, block $g$ has
$2w^2M^3m_g^{\mathrm{in}}m_g^{\mathrm{out}}$ real spectral weights, and the whole STFNO has
\begin{equation}
  2w^2M^3\sum_{g=1}^{4} m_g^{\mathrm{in}}m_g^{\mathrm{out}} = 2w^2M^3\,(30+18+10+18) = 152\,w^2M^3,
  \label{eq:stfno-params}
\end{equation}
against $200\,w^2M^3$ for a dense FNO block $\mathcal F_{10\to10}$. The sparsification thus
removes 24\% of the spectral weights. The saving is smaller than the 37\% of the 2D NIMROD
design~\cite{rahman2024stfno} because here only the continuity and induction blocks are sparse,
whereas the momentum and pressure blocks read all fields. Table~\ref{tab:blocks} lists the sizes
per block. At $w=32$ and $M=16$ the spectral weights amount to \DenseOpWthirtytwo{} real
parameters, while everything else in the network (lifting, skip connections, MLPs and projection)
has only \OtherWthirtytwo{}. The uncompressed STFNO is therefore practical only with narrow
channels and few modes. Shrinking the tensors $A_g$ is the purpose of the TT and QTT
factorizations below.

\begin{table}[htbp]
\centering
\small
\begin{tabular}{lcrrr}
\toprule
 & & \multicolumn{2}{c}{spectral weights} & \\
\cmidrule(lr){3-4}
Block & $C_{\mathrm{in}}\times C_{\mathrm{out}}$
 & \begin{tabular}[b]{@{}c@{}}complex entries\\per corner\end{tabular}
 & \begin{tabular}[b]{@{}c@{}}real\\parameters$^\dagger$\end{tabular}
 & \begin{tabular}[b]{@{}c@{}}max.\ TT\\ranks$^\ddagger$\end{tabular} \\
\midrule
momentum $\mathcal F_{10\to3}$   & $320\times96$ & 31.5M & 252M & 320, 1024, 128, 16 \\
continuity $\mathcal F_{6\to3}$  & $192\times96$ & 18.9M & 151M & 192, 1024, 128, 16 \\
pressure $\mathcal F_{10\to1}$   & $320\times32$ & 10.5M & 84M  & 320, 1024, 128, 16 \\
induction $\mathcal F_{6\to3}$   & $192\times96$ & 18.9M & 151M & 192, 1024, 128, 16 \\
\midrule
dense FNO $\mathcal F_{10\to10}$ & $320\times320$ & 105M & 839M & 320, 1024, 128, 16 \\
\bottomrule
\end{tabular}
\caption{Size of the spectral weights of each block at width $w=32$ with $M=16$ modes per axis.
$^\dagger$All four corner tensors, with real and imaginary parts counted separately.
$^\ddagger$The ranks of the four bonds at which a TT (Section~\ref{sec:tt-background}) with the
axis order $(C_{\mathrm{in}},C_{\mathrm{out}},k_x,k_y,k_z)$ represents an arbitrary corner tensor
exactly. All compressed models in this paper use a single rank of at most 16 for every bond, far
below these values except on the last bond, so the factorization is a genuine low-rank
restriction.}
\label{tab:blocks}
\end{table}

\subsection{Tensor-train and quantized tensor-train decompositions}
\label{sec:tt-background}

A tensor-train (TT) decomposition~\cite{oseledets2011tt} writes a tensor $\mathcal X$ with $L$
axes of sizes $N_1,\dots,N_L$ as a product of three-way tensors $G_\ell$, called cores,
\begin{equation}
  \mathcal X[i_1,\dots,i_L] = G_1[i_1]\,G_2[i_2]\cdots G_L[i_L],\qquad
  G_\ell\in\mathbb C^{r_{\ell-1}\times N_\ell\times r_\ell},\quad r_0=r_L=1,
  \label{eq:tt}
\end{equation}
where $i_\ell$ is the index along axis $\ell$. For a fixed index, $G_\ell[i_\ell]$ is an
$r_{\ell-1}\times r_\ell$ matrix, so every entry of $\mathcal X$ is a product of $L$ small
matrices. The numbers $r_1,\dots,r_{L-1}$ are the TT ranks, and the link between two neighbouring
cores is called a bond. Storage drops from $\prod_\ell N_\ell$ to
$\sum_\ell r_{\ell-1}N_\ell r_\ell$ entries, which grows linearly rather than exponentially with
the number of axes when the ranks are bounded. The smallest possible rank $r_\ell$ is the matrix
rank of the $\ell$-th unfolding of $\mathcal X$, the
$(N_1\cdots N_\ell)\times(N_{\ell+1}\cdots N_L)$ matrix that separates the first $\ell$ indices
from the others~\cite{oseledets2011tt}. Every tensor therefore has an exact TT with
$r_\ell=\min(N_1\cdots N_\ell,\,N_{\ell+1}\cdots N_L)$ (Table~\ref{tab:blocks}), and smaller
ranks impose a genuine low-rank structure. In neural networks the cores are trained directly by
back-propagation, and the contraction with the input never forms the dense
tensor~\cite{novikov2015tensorizing,kossaifi2023tfno}.

The quantized TT (QTT)~\cite{oseledets2010approximation,khoromskij2011quantics} applies the TT
to a reshaped tensor. An axis of size $N=2^\kappa$ is split into $\kappa$ binary axes given by
the bits $i^{(1)},\dots,i^{(\kappa)}$ of its index $i$,
\begin{equation}
  i=\sum_{b=1}^{\kappa}2^{\,\kappa-b}\,i^{(b)},\qquad i^{(b)}\in\{0,1\},
  \label{eq:qtt-bits}
\end{equation}
and the TT runs over all binary axes. Each core then has at most $2r^2$ entries when all ranks
are at most $r$, so storage grows only logarithmically with the axis sizes, as at most
$2r^2\sum_\ell\log_2 N_\ell$. The format pays off for data with structure across
scales~\cite{khoromskij2011quantics}. Axes whose size is not a power of two are zero-padded to
the next power of two. The order of the binary axes also matters: grouping them axis by axis
(serial order) or interleaving them by scale changes the ranks needed for a given accuracy.

\begin{figure}[htbp]
  \centering
  \resizebox{\textwidth}{!}{\begin{tikzpicture}[
    font=\footnotesize,
    core/.style={circle, draw, thick, fill=#1, minimum size=5.2mm, inner sep=0pt},
    core/.default=gray!15,
    bcore/.style={circle, draw, fill=#1, minimum size=3.4mm, inner sep=0pt},
    bcore/.default=gray!15,
    leg/.style={thick},
    bond/.style={line width=1.1pt},
    lab/.style={font=\scriptsize, text=black!70},
  ]
  \def\dx{1.25}
  \node[anchor=west, font=\footnotesize\bfseries] at (-0.6,0.75) {(a)};
  \node[draw, thick, fill=gray!25, rounded corners=2pt, minimum width=52mm, minimum height=6mm] (W) at (2.45,0) {$W$};
  \foreach \i/\l in {0/{C_{\mathrm{in}}{=}320},1/{C_{\mathrm{out}}{=}96},2/{k_x{=}8},3/{k_y{=}8},4/{k_z{=}16}} {
    \draw[leg] ($(W.south west)+(0.4+\i*1.1,0)$) -- ++(0,-0.35) node[below, lab] {$\l$};
  }
  \node[anchor=west, align=left] at (6.6,-0.05) {dense corner tensor: $320\cdot96\cdot8\cdot8\cdot16 = 31.5$M complex entries\\ 4 corners $\times$ 4 blocks at $w{=}32$: 319M complex (637M real)};
  \begin{scope}[shift={(0,-2.0)}]
    \node[anchor=west, font=\footnotesize\bfseries] at (-0.6,0.75) {(b)};
    \foreach \i/\l/\c in {0/{320}/red!15,1/{96}/blue!15,2/{8}/gray!15,3/{8}/gray!15,4/{16}/gray!15} {
      \node[core=\c] (t\i) at (\i*\dx,0) {$G_{\pgfmathparse{int(\i+1)}\pgfmathresult}$};
      \draw[leg] (t\i.south) -- ++(0,-0.35) node[below, lab] {$\l$};
    }
    \foreach \i [evaluate=\i as \j using int(\i+1)] in {0,...,3} \draw[bond] (t\i) -- node[above, lab] {$r$} (t\j);
    \node[anchor=west, align=left] at (6.6,-0.05) {STFNO-TT: 5 cores $G_k\in\mathbb C^{r_{k-1}\times n_k\times r_k}$\\ $r{=}14$: 26.7K complex per corner ($1180\times$ smaller)};
  \end{scope}
  \begin{scope}[shift={(0,-4.05)}]
    \node[anchor=west, font=\footnotesize\bfseries] at (-0.6,0.75) {(c)};
    \node[core=red!15] (q0) at (0,0) {}; \draw[leg] (q0.south) -- ++(0,-0.35) node[below, lab] {320};
    \node[core=blue!15] (q1) at (0.8,0) {}; \draw[leg] (q1.south) -- ++(0,-0.35) node[below, lab] {96};
    \draw[bond] (q0) -- (q1);
    \def\prev{q1}
    \foreach \i in {0,...,9} {
      \pgfmathsetmacro{\xx}{1.45+\i*0.48 + (\i>2)*0.22 + (\i>5)*0.22}
      \node[bcore] (b\i) at (\xx,0) {};
      \draw[leg] (b\i.south) -- ++(0,-0.3) node[below, lab] {2};
      \draw[bond] (\prev) -- (b\i);
      \xdef\prev{b\i}
    }
    \draw[decorate, decoration={brace, amplitude=3pt, mirror}] ($(b0.south)+(-0.15,-0.75)$) -- node[below=2pt, lab] {$k_x$: $7{\to}2^3$} ($(b2.south)+(0.15,-0.75)$);
    \draw[decorate, decoration={brace, amplitude=3pt, mirror}] ($(b3.south)+(-0.15,-0.75)$) -- node[below=2pt, lab] {$k_y$: $7{\to}2^3$} ($(b5.south)+(0.15,-0.75)$);
    \draw[decorate, decoration={brace, amplitude=3pt, mirror}] ($(b6.south)+(-0.15,-0.75)$) -- node[below=2pt, lab] {$k_z$: $14{\to}2^4$} ($(b9.south)+(0.15,-0.75)$);
    \node[anchor=west, align=left] at (6.6,-0.05) {STFNO-QTT3 (spatial modes quantized):\\ 12 cores, binary cores $\in\mathbb C^{r\times2\times r}$\\ $r{=}12$, $M{=}14$: 20.3K complex per corner};
  \end{scope}
  \begin{scope}[shift={(0,-6.35)}]
    \node[anchor=west, font=\footnotesize\bfseries] at (-0.6,0.75) {(d)};
    \def\prev{}
    \foreach \i in {0,...,25} {
      \pgfmathsetmacro{\xx}{\i*0.215 + (\i>8)*0.18 + (\i>15)*0.18 + (\i>18)*0.12 + (\i>21)*0.12}
      \pgfmathsetmacro{\cc}{\i<9 ? 1 : (\i<16 ? 2 : 3)}
      \ifnum\cc=1 \node[bcore=red!15, minimum size=2.3mm] (d\i) at (\xx,0) {};\fi
      \ifnum\cc=2 \node[bcore=blue!15, minimum size=2.3mm] (d\i) at (\xx,0) {};\fi
      \ifnum\cc=3 \node[bcore, minimum size=2.3mm] (d\i) at (\xx,0) {};\fi
      \draw (d\i.south) -- ++(0,-0.22);
      \ifnum\i>0 \pgfmathtruncatemacro{\pp}{\i-1}\draw[line width=0.8pt] (d\pp) -- (d\i);\fi
    }
    \draw[decorate, decoration={brace, amplitude=3pt, mirror}] ($(d0.south)+(-0.1,-0.4)$) -- node[below=2pt, lab] {$C_{\mathrm{in}}$: $320{\to}2^9$} ($(d8.south)+(0.1,-0.4)$);
    \draw[decorate, decoration={brace, amplitude=3pt, mirror}] ($(d9.south)+(-0.1,-0.4)$) -- node[below=2pt, lab] {$C_{\mathrm{out}}$: $96{\to}2^7$} ($(d15.south)+(0.1,-0.4)$);
    \draw[decorate, decoration={brace, amplitude=3pt, mirror}] ($(d16.south)+(-0.1,-0.4)$) -- node[below=2pt, lab] {$k_x,k_y,k_z$: 3+3+4} ($(d25.south)+(0.1,-0.4)$);
    \node[anchor=west, align=left] at (6.6,-0.05) {STFNO-QTT5 (channels also quantized):\\ 26 binary cores, $r{=}12$: 7.0K complex per corner};
  \end{scope}
\end{tikzpicture}}
  \caption{Tensor-network diagrams for one corner tensor of the momentum block at width $w=32$
  (circles are cores, vertical legs are tensor axes, horizontal links are bonds of rank $r$).
  (a) Dense tensor. (b) STFNO-TT: one core per axis. (c) STFNO-QTT3: the three mode axes are
  quantized into $3+3+4$ binary cores (with $M=14$ modes, the mode axes of size 7, 7 and 14 are
  zero-padded to 8, 8 and 16). (d) STFNO-QTT5: the channel axes are quantized as well ($320\to2^9$,
  $96\to2^7$), giving 26 binary cores.}
  \label{fig:ttqtt}
\end{figure}
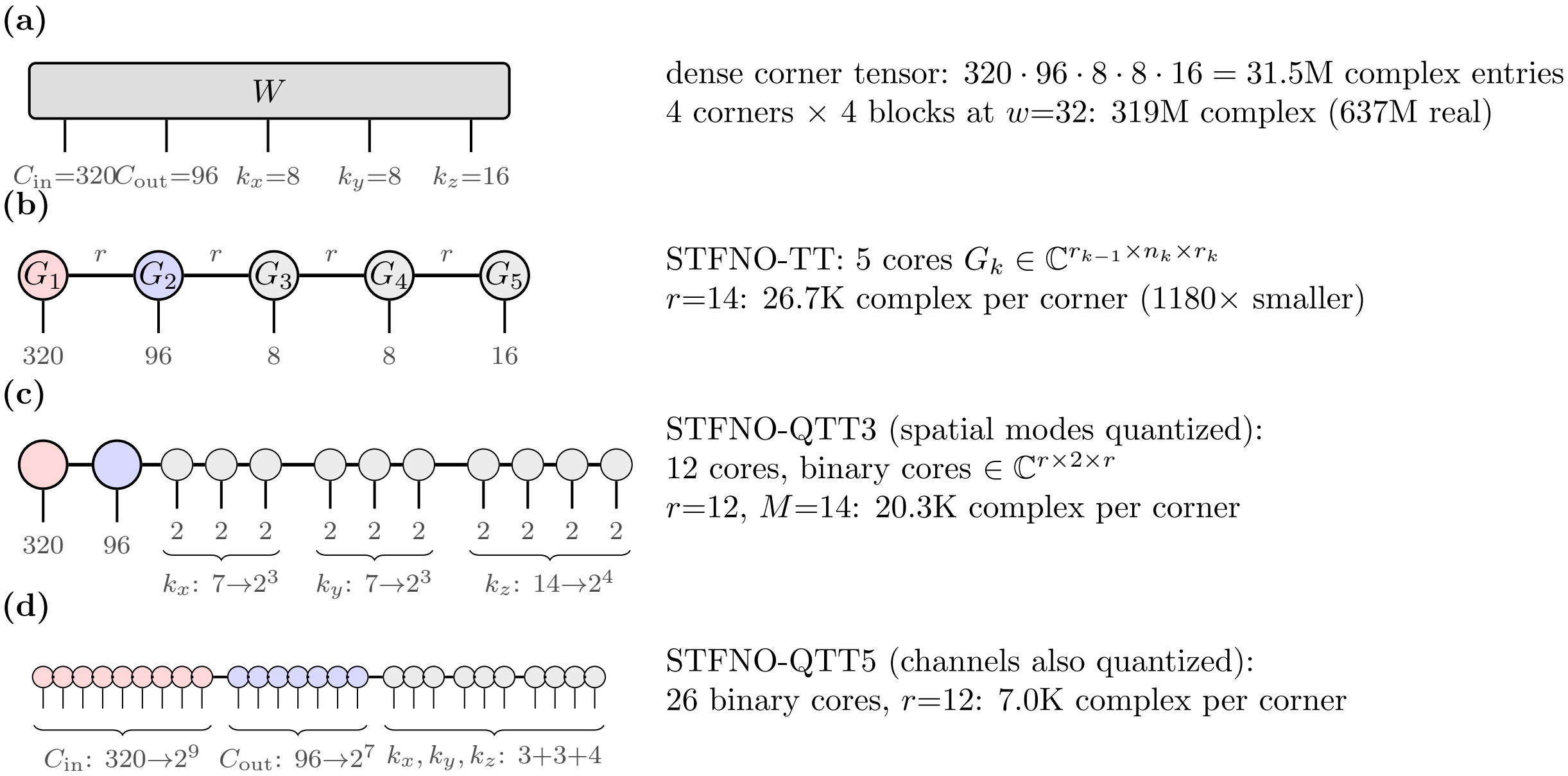

Figure~\ref{fig:ttqtt} shows both formats for one corner tensor~\eqref{eq:corner} of the
momentum block. In all our models a single rank, denoted $r$ from here on, is used for every
bond.

\section{Compressing STFNO}
\label{sec:method}

\subsection{STFNO-TT and STFNO-QTT}
\label{sec:stfno-tt}

STFNO-TT replaces each of the 16 corner tensors (4 blocks $\times$ 4 corners) by a complex TT
with five cores, one for each of the two channel axes and the three mode axes, in the order
$(C_{\mathrm{in}},C_{\mathrm{out}},k_x,k_y,k_z)$ (Figure~\ref{fig:ttqtt}b).
The forward pass never forms the dense tensor: the Fourier transform of the input is contracted
directly with the cores in a single \texttt{einsum} call (greedy contraction path). For the momentum block at $w=32$,
$M=16$ and $r=14$, a corner shrinks from 31.5M to 26.7K complex entries; over the whole model the
spectral weights go from \DenseOpWthirtytwo{} to \TTopparams{} real parameters.

STFNO-QTT quantizes either only the three mode axes (STFNO-QTT3, 12 cores per corner,
Figure~\ref{fig:ttqtt}c) or all five axes (STFNO-QTT5, 24--26 cores,
Figure~\ref{fig:ttqtt}d). The Fourier transform of the input is zero-padded and reshaped into
the same binary axes, contracted with the cores, and the result is cropped back. The binary cores are ordered
serially (all bits of one axis before the next axis).

\subsection{Real-space operator: ST-NO-QTT}
\label{sec:stno}

\begin{figure}[htbp]
  \centering
  \resizebox{\textwidth}{!}{\begin{tikzpicture}[
    font=\footnotesize,
    bc/.style={circle, draw, fill=#1, minimum size=2.4mm, inner sep=0pt},
    lab/.style={font=\scriptsize, text=black!70},
  ]
  \def\sp{0.24}
  \def\groups{10/blue!25/{c}, 5/blue!12/{x}, 5/blue!12/{y}, 5/blue!12/{z}, 8/red!25/{c'}, 5/red!12/{x'}, 5/red!12/{y'}, 5/red!12/{z'}}
  \newcount\k \k=0
  \pgfmathsetmacro{\x}{0}
  \xdef\xpos{0}
  \foreach \n/\c/\l [count=\g] in \groups {
    \xdef\gstart{\the\k}
    \foreach \j in {1,...,\n} {
      \pgfmathsetmacro{\xx}{\xpos}
      \node[bc=\c] (c\the\k) at (\xx,0) {};
      \ifnum\g<5
        \draw[blue!60!black] (c\the\k.north) -- ++(0,0.45);   %
      \else
        \draw[red!70!black] (c\the\k.south) -- ++(0,-0.3);    %
      \fi
      \ifnum\k>0 \pgfmathtruncatemacro{\pp}{\the\k-1}\draw[line width=0.8pt] (c\pp) -- (c\the\k);\fi
      \global\advance\k by 1
      \pgfmathsetmacro{\nx}{\xpos+\sp}\xdef\xpos{\nx}
    }
    \pgfmathtruncatemacro{\gend}{\the\k-1}
    \ifnum\g<5
      \draw[decorate, decoration={brace, amplitude=2.5pt, mirror}] ($(c\gstart.south)+(-0.08,-0.4)$) -- node[below=2pt, lab] {$\l$} ($(c\gend.south)+(0.08,-0.4)$);
    \else
      \draw[decorate, decoration={brace, amplitude=2.5pt, mirror}] ($(c\gstart.south)+(-0.08,-0.4)$) -- node[below=2pt, lab] {$\l$} ($(c\gend.south)+(0.08,-0.4)$);
    \fi
    \pgfmathsetmacro{\nx}{\xpos+0.14}\xdef\xpos{\nx}
  }
  \node[draw, thick, fill=blue!8, rounded corners=2pt, minimum height=5mm, anchor=south west, inner sep=2pt]
       (vin) at ($(c0.north)+(-0.15,1.15)$) {\makebox[66mm]{$h_{\mathrm{in}}[c,x,y,z]$ \;(binary-reshaped, contracted)}};
  \foreach \i in {0,...,24} \draw[blue!60!black, densely dotted] ($(c\i.north)+(0,0.45)$) -- ($(c\i.north)+(0,1.15)$);
  \node[anchor=north west, align=left, font=\scriptsize] at ($(c25.south)+(-0.1,-1.05)$) {free legs $\Rightarrow$ output $[c',x',y',z']$};
  \node[anchor=south west, align=left, font=\scriptsize] at ($(c26.north)+(0,0.25)$) {48 binary cores $\in\mathbb R^{r\times2\times r}$\\
     dense equivalent: $620\cdot32^3\cdot186\cdot32^3\approx1.2{\times}10^{14}$ entries\\
     QTT, $r{=}20$: 36.9K parameters; no FFT, no mode truncation};
\end{tikzpicture}}
  \caption{ST-NO-QTT: the 8-way real-space kernel $\Lambda_g$ of the momentum block at width
  $w=62$ as a QTT with 48 binary cores. The legs of the input axes (blue) are contracted with the
  binary-reshaped input $h_{\mathrm{in}}$; the legs of the output axes (red) remain free and form
  the output.}
  \label{fig:stno}
\end{figure}
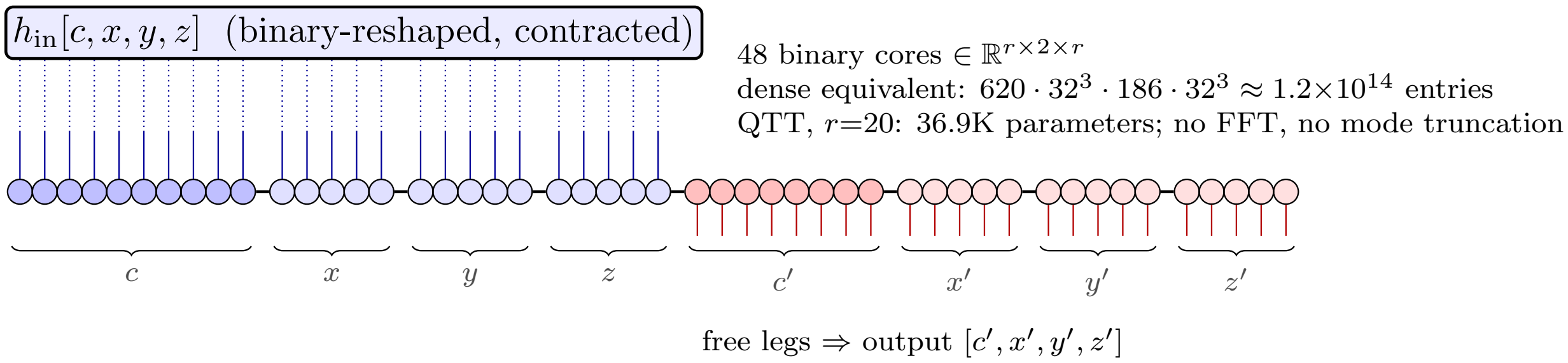

A Fourier layer is a convolution truncated to low frequencies, so it assumes that the operator is
the same at every grid point, periodic along every axis and band-limited. These assumptions hold
only approximately for the NIMROD data: the radial axis runs between two boundaries, and the
equilibrium, and hence the coefficients of the update, varies with the radial coordinate $s$ and
the poloidal angle $\theta$; only the toroidal direction is a true symmetry. To test what is lost
without these priors, ST-NO-QTT drops the Fourier transform and replaces the spectral
convolution $\mathcal K_g$ in~\eqref{eq:block} by a general linear map on the full grid,
\begin{equation}
  (\Lambda_g h_{\mathrm{in}})[c',x',y',z'] = \sum_{c,x,y,z}
    \Lambda_g[c,x,y,z,c',x',y',z']\; h_{\mathrm{in}}[c,x,y,z],
  \label{eq:realop}
\end{equation}
where $(x,y,z)$ and $(x',y',z')$ are the grid indices of the input and output points along the
three axes, and $c$ and $c'$ are the input and output channels as before. The kernel $\Lambda_g$
is far too large to store densely: for the momentum block at width $w=62$, it has
$620\cdot32^3\cdot186\cdot32^3\approx1.2\times10^{14}$ entries. We store it as a real-valued QTT
over all eight axes. The channel axes are padded to $2^{10}$ and $2^{8}$, and each spatial axis
has $32=2^5$ points, which gives 46--48 binary cores per block (Figure~\ref{fig:stno}). The cores
of the input axes are placed before those of the output axes; we found this serial order to be
at least as accurate as interleaved and channel-first orders while using the least memory during
contraction. The input is reshaped into binary axes and contracted with the chain of cores,
which leaves the output axes free.

\subsection{Baselines}
\label{sec:baselines}

\textbf{Uncompressed STFNO} is the architecture of Section~\ref{sec:stfno} with dense corner
tensors. \textbf{FNO} is the same network with the four blocks replaced by a single dense block
$\mathcal F_{10\to10}$ (no sparsification), and \textbf{FNO-TT} is that dense block with a TT
spectral weight, the TFNO-style~\cite{kossaifi2023tfno} counterpart of STFNO-TT. All models share
the same lifting, single Fourier layer, MLP, projection and training protocol, so differences
are due to the operator alone. We also report the \textbf{persistence}
baseline, the trivial forecast that nothing changes between snapshots: $\hat u_{k+1}=u_k$, where
$\hat u_{k+1}$ denotes a prediction of the fields $u_{k+1}$. Its
error, evaluated with the same metric and splits as for the learned models, is the relative change
of the fields over one snapshot interval. It equals \PersistMean{} and comes almost entirely from
the velocity components, which change by \PersistV{} per snapshot, whereas the pressure changes
by only \PersistP{}. The error of a learned model should be judged against this value rather than
against zero.

\section{Experimental setup}
\label{sec:setup}

\textbf{Splits and normalization.} The 259 snapshots give 257 input/output pairs, which are
randomly split into 128 training and 129 test pairs. The split is drawn from the run's random
seed, so the multi-seed results below vary both the parameter initialization and the split. Each field is normalized with its mean and standard deviation over all snapshots. 

\textbf{Training.} All models are trained for 400 epochs with Adam (learning rate $10^{-3}$,
weight decay $10^{-4}$), batch size 1, and cosine annealing of the learning rate over all
iterations. The loss is the relative $L_2$ error $\|\hat u_{k+1}-u_{k+1}\|_2/\|u_{k+1}\|_2$ of
the predicted fields, with the norm taken jointly over all 10
channels and grid points of a training sample. Similarly, the test error is the same relative $L_2$ error averaged over the test samples.

\textbf{Sweeps and selection.} A configuration of a model is given by its rank $r$ (for the
compressed models), its number of modes per axis $M$ (for the spectral models) and its width $w$.
STFNO-TT, STFNO-QTT3, STFNO-QTT5 and the uncompressed STFNO were swept over
$r\in\{1,\dots,16\}$, $M\in\{4,6,\dots,16\}$ and $w\in\{2,\dots,64\}$; ST-NO-QTT over
$r\in\{3,\dots,32\}$ and $w\in\{4,\dots,64\}$; the dense FNO over $w\in\{4,8,16\}$ and
$M\in\{12,16\}$; and FNO-TT over $r\in\{4,8,12,14,16\}$ at $M=16$ and $w=32$. We omit the 53
ST-NO-QTT runs with $r\le2$ or $w=2$, whose errors of 0.021--0.030 are close to or above the
persistence error. In total the sweep has 901 configurations, each run once with random seed 0. For
each method, the configuration with the lowest seed-0 test error, which we call its selected
configuration, was then retrained with \HLnseeds{} seeds.

\textbf{Compute.} During the configuration sweeps, each run had its own GPU but shared its node with other jobs, so the wall-clock times of these runs are not comparable and we do not report them. The timing results in Table~\ref{tab:main} were measured separately, with each model running alone on one GPU. 

\section{Results and discussion}
\label{sec:results}

Section~\ref{sec:comparison} compares all methods, and Section~\ref{sec:ablation} examines how
the rank, the width and the number of modes affect the compressed models.  Test errors are
reported in two forms. An error given as a mean $\pm$ a half-width is the average over several
random seeds and train/test splits, together with the half-width of its 95\% confidence
interval; all comparisons between methods are based on these values. Some errors come from the
hyperparameter sweep, in which each configuration was run only once (seed 0). We state this
wherever such a value is quoted, and use these values only to illustrate trends across
configurations.

\subsection{Overall model comparison}
\label{sec:comparison}

\begin{table}[htbp]
\centering
\resizebox{\textwidth}{!}{%
\begin{tabular}{llrrcrr}
\toprule
 & & \multicolumn{2}{c}{Parameters} & Test $L_2$ & Train & Infer. \\
\cmidrule(lr){3-4}
Method & Configuration & operator & total & (mean $\pm$ 95\% CI) & s/epoch & ms \\
\midrule
\multicolumn{7}{l}{\emph{Most accurate configurations}} \\
STFNO-TT & $r{=}14, M{=}16, w{=}32$ & \TTopparams & \TTparams & $\mathbf{\TTmean}\pm\TTci$ & \TTtrain & \TTinfer \\
STFNO-QTT3 & $r{=}12, M{=}14, w{=}32$ & \QTTthreeopparams & \QTTthreeparams & $\QTTthreemean\pm\QTTthreeci$ & \QTTthreetrain & \QTTthreeinfer \\
STFNO-QTT5 & $r{=}12, M{=}14, w{=}32$ & \QTTfiveopparams & \QTTfiveparams & $\QTTfivemean\pm\QTTfiveci$ & \QTTfivetrain & \QTTfiveinfer \\
ST-NO-QTT & $r{=}12, w{=}14$ & 47K & \textbf{99K} & $0.01806\pm0.00044$ & 8.5\rlap{$^\ddagger$} & 30.5\rlap{$^\ddagger$} \\
STFNO & $M{=}16, w{=}8$ & \STFNOopparams & \STFNOparams & $\STFNOmean\pm\STFNOci$ & \STFNOtrain & \STFNOinfer \\
FNO-TT & $r{=}14, M{=}16, w{=}32$ & \FNOTTopparams & \FNOTTparams & $\FNOTTmean\pm\FNOTTci$ & \FNOTTtrain & \FNOTTinfer \\
FNO & $M{=}16, w{=}8$ & \FNOopparams & \FNOparams & $\FNOmean\pm\FNOci$ & \textbf{\FNOtrain} & \textbf{\FNOinfer} \\
\midrule
\multicolumn{7}{l}{\emph{Common configuration} ($M=16$, $w=32$, $r=14$)} \\
STFNO-TT & $r{=}14, M{=}16, w{=}32$ & \TTopparams & \TTparams & $\mathbf{\TTmean}\pm\TTci$ & \TTtrain & \TTinfer \\
STFNO-QTT3 & $r{=}14, M{=}16, w{=}32$ & 731K & 988K & $0.01699\pm0.00101$ & 10.9\rlap{$^\ddagger$} & 36.9\rlap{$^\ddagger$} \\
STFNO-QTT5 & $r{=}14, M{=}16, w{=}32$ & 291K & 548K & $0.01808\pm0.00156$ & 18.1\rlap{$^\ddagger$} & 63.8\rlap{$^\ddagger$} \\
ST-NO-QTT & $r{=}14, w{=}32$ & 68K & \textbf{325K} & $0.01816\pm0.00109$ & 8.8\rlap{$^\ddagger$} & 31.6\rlap{$^\ddagger$} \\
STFNO & $M{=}16, w{=}32$ & \DenseOpWthirtytwo & \STFNOwThirtyTwoParams & $0.01408\pm0.00080$ & \STFNOwThirtyTwoTrain & \STFNOwThirtyTwoInfer \\
FNO-TT & $r{=}14, M{=}16, w{=}32$ & \FNOTTopparams & \FNOTTparams & $\FNOTTmean\pm\FNOTTci$ & \textbf{\FNOTTtrain} & \textbf{\FNOTTinfer} \\
FNO & $M{=}16, w{=}32$ & 838.9M & 839.6M & $0.01331\pm0.00093$ & 17.7\rlap{$^\ddagger$} & 18.4\rlap{$^\ddagger$} \\
\midrule
Persistence $\hat u_{k+1}=u_k$ & -- & 0 & 0 & $0.02219\pm0.00068$ & -- & -- \\
\bottomrule
\end{tabular}}
\caption{All methods at their selected configurations (rank $r$, modes per axis $M$ and width $w$
with the lowest seed-0 test error in the sweep) and at one common configuration. For STFNO-TT and FNO-TT the two configurations coincide. Bold: the smallest total
parameter count, mean test error and times within each group. ``Operator'' counts only
the spectral or real-space weights; ``total'' adds the lifting, skip, MLP and projection layers.
Test $L_2$: mean $\pm$ 95\% confidence half-width (Student $t$) over \HLnseeds{} seeds, each with
its own random train/test split. Times: training seconds per epoch (128 samples) and inference
milliseconds per sample, measured with each model alone on one A100 GPU (batch size 1, 32-bit). $^\ddagger$Time taken from the logs of the accuracy runs; where both are available, these agree with the separate timing measurement to within 1\% for inference and 10\% for training.
}
\label{tab:main}
\end{table}

\textbf{Accuracy, size and cost.} The top half of Table~\ref{tab:main} lists each method at its most accurate configuration during the seed-0 sweep, and retrained with \HLnseeds{} seeds. The bottom half shows the results at one common configuration: $M=16$, $w=32$, $r=14$ (note that $M$ doesn't apply to ST-NO-QTT, and $r$ doesn't apply to uncompressed models). Overall, STFNO-TT is the most accurate
model. Its test error of \TTmean{} with \TTparams{} parameters is \TTvsSTFNOacc{} lower
than that of the uncompressed STFNO (\STFNOmean) with \TTvsSTFNOcomp{} fewer
parameters, and about $2.7\times$ lower than the persistence error baseline (\PersistMean). FNO-TT, its
counterpart without sparsification, reaches \FNOTTmean; the dense FNO is likewise at least as accurate as the uncompressed STFNO. On
this dataset the gain in accuracy therefore comes from the low-rank factorization that acts as a regularizer, and the block sparsity of
STFNO doesn't affect accuracy significantly. The QTT models (STFNO-QTT3, STFNO-QTT5 and ST-NO-QTT)
have 49--405$\times$ fewer parameters than the uncompressed STFNO and remain better than
persistence, but they are less accurate than STFNO-TT. Among them, ST-NO-QTT is the smallest
model in Table~\ref{tab:main}: it has 99K parameters, of which only 47K belong to the QTT kernels,
and is about $5\times$ smaller than STFNO-QTT5 and $10\times$ smaller than STFNO-TT. Although it
uses neither a Fourier transform nor a truncation to low-frequency modes, its test error (0.01806)
is comparable to that of STFNO-QTT5 (\QTTfivemean), lies within the confidence interval of
STFNO-QTT3 (\QTTthreemean), and is about 19\% lower than the persistence error. The common configuration confirms this
ranking: the TT factorization lowers the error by 42\% for STFNO and by 34\% for FNO with about
$650\times$ fewer parameters, whereas the QTT models stay above the uncompressed STFNO. The
uncompressed models are less accurate at $w=32$ than at their best configuration of width $w=8$, while the TT
models are at their best there, so the low-rank constraint acts as a regularizer as well as a
compression. That said, the compressed operators trade parameters for computation. At the selected
configurations STFNO-TT needs \TTtrain{}\,s per epoch against \STFNOtrain{}\,s for the
uncompressed STFNO, but at the common configuration the uncompressed STFNO needs
\STFNOwThirtyTwoTrain{}\,s, so there the TT model is smaller, more accurate and faster to train.
The QTT variants are the slowest spectral models (\QTTthreetrain{} and \QTTfivetrain{}\,s per
epoch), because their long chains of binary cores lead to many small contraction operations, difficult for achieving good GPU performance. 

\begin{figure}[htbp]
  \centering
  \includegraphics[width=0.85\textwidth]{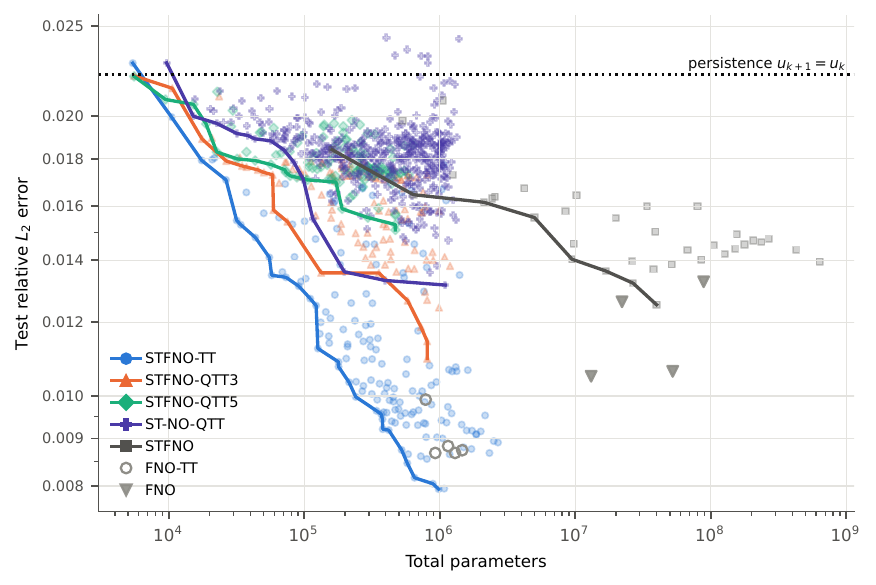}
  \caption{Test error versus total parameter count for every configuration of the sweep (single
  runs with seed 0; light markers) and, for each method, the Pareto frontier of error versus
  size (lines). Dotted line: persistence forecast.}
  \label{fig:pareto}
\end{figure}

\textbf{Accuracy across model sizes.} Figure~\ref{fig:pareto} shows the test error against the
total parameter count for all 901 configurations of the sweep, and each dot represents a single run. The Pareto frontier of
STFNO-TT is the lowest of all methods for every budget above about 20K parameters, and STFNO-TT
matches the best seed-0 error of the uncompressed STFNO with only 122K parameters, about
$330\times$ fewer. The Pareto frontiers of STFNO-QTT3 and ST-NO-QTT are the next lowest and lie close to each
other, followed by that of STFNO-QTT5. Compared with the uncompressed models, the advantage of all four
compressed models is their model size. They cover the range from $10^4$ to about $10^6$
parameters, whereas the uncompressed STFNO needs between $10^5$ and $10^9$ parameters and the
dense FNO more than $10^7$, and wherever the sizes overlap each compressed model is more accurate
than the uncompressed STFNO.
The drawback of the QTT models is the accuracy they can reach: their Pareto frontiers end at
errors of 0.011 (STFNO-QTT3), 0.013 (ST-NO-QTT) and 0.015 (STFNO-QTT5), none of which improves
on the best run of the dense FNO (0.0105). Only STFNO-TT continues to improve up to one million
parameters and falls below both uncompressed models, as does FNO-TT. These trends agree with
Table~\ref{tab:main}, in which STFNO-TT and FNO-TT are the most accurate models and the QTT
models exchange accuracy for size. 

\begin{figure}[htbp]
  \centering
  \includegraphics[width=\textwidth]{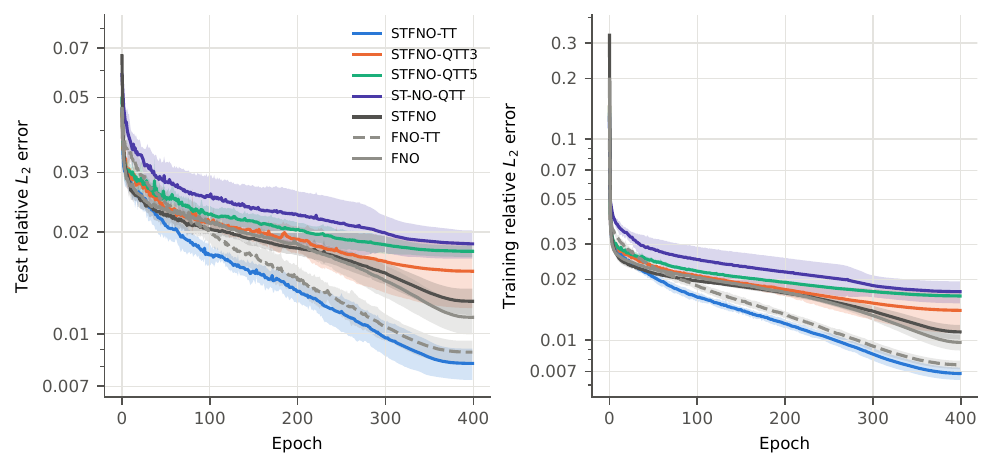}
  \caption{Test (left) and training (right) error versus epoch at each method's selected
  configuration (for ST-NO-QTT, at $r=20$ and $w=62$). Lines: mean over \HLnseeds{} seeds; shaded bands: 95\% confidence interval of the
  mean at each epoch.}
  \label{fig:learningcurves}
\end{figure}

\textbf{Training behaviour.} Figure~\ref{fig:learningcurves} shows the training and test errors
over the 400 epochs, averaged over the seeds, with 95\% confidence bands. The ranking of the
models at the end of training agrees with Table~\ref{tab:main}. The two TT models separate from
the other models early in training: STFNO-TT attains the lowest test error after about 50
epochs, and the error of FNO-TT falls below that of all remaining models after about 150 epochs. The errors of both models continue to decrease until the learning rate has decayed, and their narrow confidence bands indicate that their accuracy is robust to the seed and to the train/test split. The uncompressed STFNO and the dense FNO converge more slowly and to higher errors. For the QTT models, convergence is slower still: the errors of STFNO-QTT5 and ST-NO-QTT decrease only marginally after the first 100 epochs. STFNO-QTT3 has the widest confidence band of all models, because its five runs converge to two distinct error levels (about 0.012 and 0.017). For every model, the training error remains close to the test error throughout training. This indicates that none of the models overfits appreciably, even with only 128 training pairs, and that the higher errors of the QTT models are caused by limited expressiveness or a more difficult optimization problem rather than by overfitting.

\textbf{Summary.} Among the compressed models, STFNO-TT is consistently the most accurate on
this dataset. The results of this section suggest three explanations: First, the spectral models incorporate a prior
that matches the data. The fields are smooth, and the change between consecutive snapshots is
dominated by low-frequency content (Figure~\ref{fig:fields}), so that restricting the spectral
weights to at most 16 of the 32 modes per axis discards little information. ST-NO-QTT has no
such prior and must learn this structure from the data, which is consistent with its higher
error. Second, the TT and QTT formats use their ranks differently. In the TT format, each mode
axis and each channel axis is represented by a single core, so that the bonds need to represent
only the correlations between axes. In the QTT format, each axis is split into binary factors,
and the bonds must also represent the structure within each axis. At equal rank, less capacity
therefore remains for the correlations between axes, which is consistent with the lower accuracy
and the larger seed-to-seed variability of the QTT models (Table~\ref{tab:main} and
Figure~\ref{fig:learningcurves}). Third, the low-rank constraint acts as a regularizer. The
accuracy of the uncompressed STFNO decreases when its width is increased from 8 to 32, whereas
STFNO-TT is most accurate at $w=32$ (Table~\ref{tab:main}). At $w=32$ and $M=16$, the
uncompressed STFNO has \DenseOpWthirtytwo{} spectral weights, which must be learned from only
128 training pairs. STFNO-TT represents the same weights by a TT with ranks of at most 16, which
has only \TTopparams{} parameters. With so few parameters to learn, the width can be increased
without the loss of accuracy observed for the uncompressed STFNO.

\subsection{Ablation study}
\label{sec:ablation}

This section provides ablation studies to examine how the accuracy of the compressed models depends on the rank $r$, the
width $w$ and the number of modes $M$.

\begin{figure}[htbp]
  \centering
  \includegraphics[width=\textwidth]{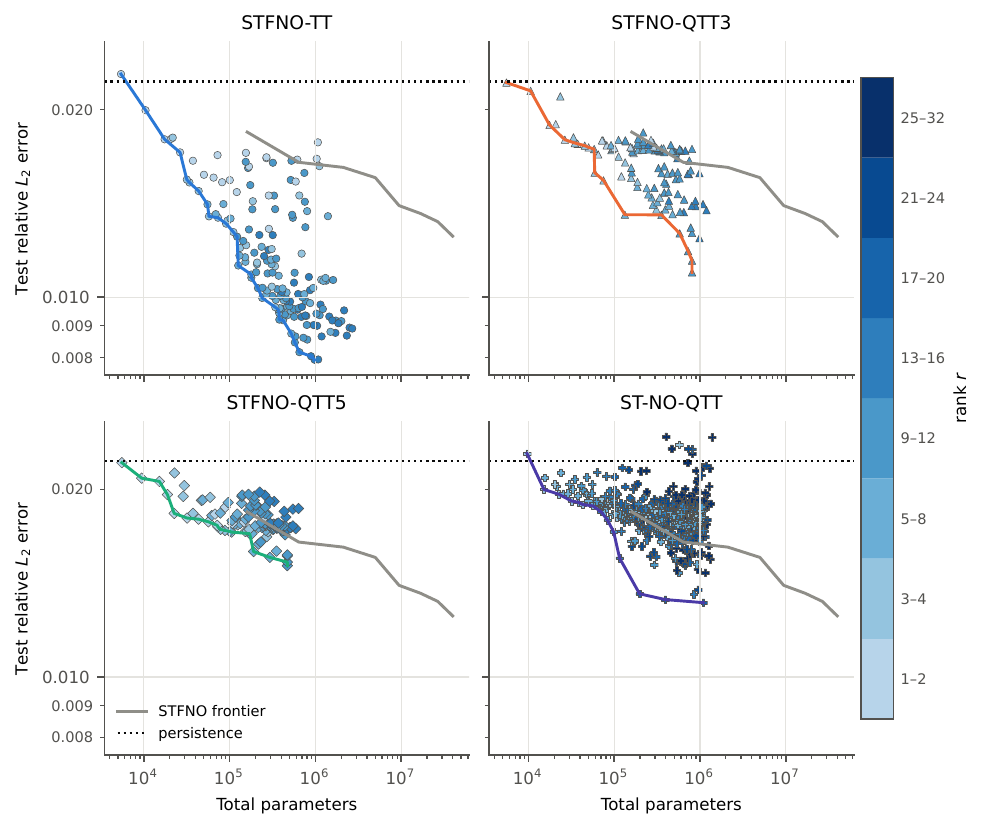}
  \caption{Test error versus total parameter count for each compressed method, coloured by the
  rank (single runs with seed 0, all modes and widths). The grey line is the Pareto frontier of the
  uncompressed STFNO and the dotted line the persistence error, for reference.}
  \label{fig:rankcolor}
\end{figure}

\textbf{Effect of the rank over the whole sweep.} Figure~\ref{fig:rankcolor} shows all
configurations of each compressed model, coloured by rank, together with the Pareto frontier of
the uncompressed STFNO as the baseline. The influence of the rank differs between the models. For STFNO-TT, the rank is the main factor that determines the accuracy: the rank increases along the Pareto frontier, the median error over all widths and numbers of modes decreases steadily from $r=1$ to $r\approx10$ and changes little for larger ranks, and the most accurate configurations have $r=13$--15. For the three QTT models, the rank has little influence on the accuracy. The median error remains between 0.014 and 0.018 for STFNO-QTT3 and close to 0.018 for STFNO-QTT5 and ST-NO-QTT at all ranks. Of the other two hyperparameters, only the
width has an effect on the QTT models: the median error of STFNO-QTT3 decreases from 0.018 at
$w=8$ to 0.014 at $w=32$, whereas the errors of STFNO-QTT5 and ST-NO-QTT improve only up to
$w\approx16$, and the number of modes has no systematic effect (see below). The error of the
QTT models thus saturates as the rank, the width and the number of modes increase. This
suggests that their accuracy is limited not by the number of parameters but by the QTT format
itself, that is, by the splitting of each axis into binary factors, or by the difficulty of
training it. Figure~\ref{fig:rankcolor} also allows a comparison with the uncompressed STFNO at equal model size. Every STFNO-TT configuration and nearly all STFNO-QTT3 and STFNO-QTT5 configurations lie
below the Pareto frontier of the uncompressed STFNO, which shows that the advantage of these models over the uncompressed STFNO does not require a careful choice of the rank. In contrast, the configurations of ST-NO-QTT are distributed on both sides of the Pareto frontier of STFNO, with about 40\% of them below it.

\begin{figure}[htbp]
  \centering
  \includegraphics[width=0.605\textwidth]{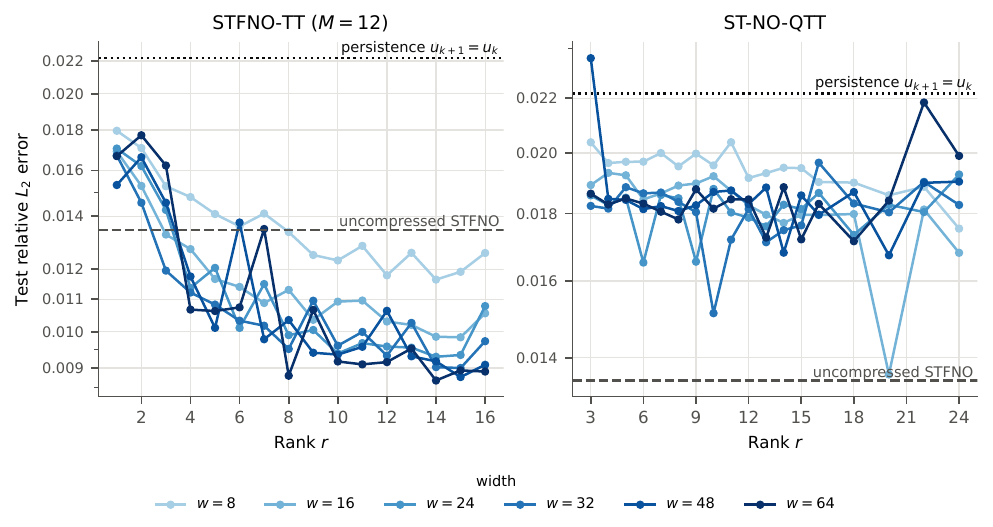}\hfill
  \raisebox{0.048\textwidth}{\includegraphics[width=0.385\textwidth]{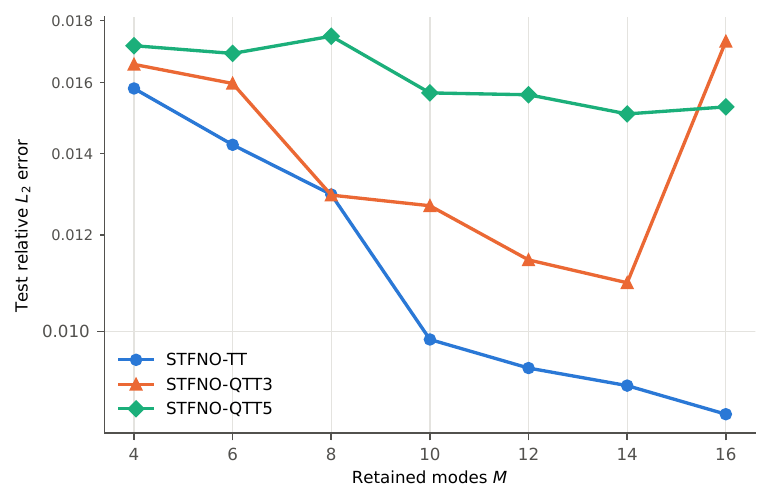}}
  \caption{Left and middle: test error versus rank for STFNO-TT at $M=12$ (left) and ST-NO-QTT
  (middle), one curve per width. For ST-NO-QTT at $w\in\{32,64\}$ and
  $r\in\{4,8,12,16,20,24\}$, each point is the mean of 3 seeds, all other points are single runs. Dashed line: uncompressed
  STFNO at $M=12$, $w=8$ (mean over 15 seeds). Dotted line: persistence. Right: test error versus
  the number of modes $M$ for STFNO-TT, STFNO-QTT3 and STFNO-QTT5 at $r=12$, $w=32$ (one
  run with seed 0 per value of $M$).}
  \label{fig:rank-scaling}
\end{figure}

\textbf{Effect of the rank and the width.} Figure~\ref{fig:rank-scaling} (left and middle)
shows the test error as a function of the rank for widths from 8 to 64, for STFNO-TT at $M=12$ and
for ST-NO-QTT. For STFNO-TT, the accuracy improves with both the rank and the width. The error decreases rapidly up to $r\approx8$ and more slowly for larger ranks, reaching about 0.009 at $r=14$--16 for $w\ge32$. This slower decrease is expected. The rank of the bond adjacent to the last mode axis cannot exceed 12, the size of that axis at $M=12$, so that for $r>12$ only the other three bonds are effectively increasing. Averaged over $r\ge14$, the error decreases from 0.0120
at $w=8$ to 0.0088 at $w=64$. For $w\ge16$ and $r\ge4$, STFNO-TT is more accurate than the best uncompressed STFNO. In contrast, the accuracy of ST-NO-QTT improves with neither the rank nor the width. Its mean error remains close to 0.018 at every width. For $r\ge16$, the errors of some runs exceed the persistence error, which indicates that a large rank makes the training of ST-NO-QTT less reliable without improving its accuracy. Conversely, ST-NO-QTT attains its accuracy already at small ranks and widths, which explains why the configuration with only 99K parameters in Table~\ref{tab:main} is as accurate as much larger ones. That neither the rank nor the width improves ST-NO-QTT indicates that its accuracy is limited by its training rather than by its size. Its training error remains nearly as high as its test error (Figure~\ref{fig:learningcurves}), and the two runs with the lowest test error in the sweep (about 0.013; Figures~\ref{fig:pareto} and~\ref{fig:rankcolor}) were not reproduced when their configurations were trained again with other seeds.

\textbf{Effect of the number of modes.} Figure~\ref{fig:rank-scaling} (right) shows the error as
a function of the number of modes at $r=12$ and $w=32$, with a single run per value of $M$. The error of STFNO-TT decreases monotonically from 0.0158 at $M=4$ to 0.0086 at $M=16$, which shows that additional modes improve the accuracy when the spectral weights are in TT form. The error of
STFNO-QTT5 is almost independent of $M$. The error of STFNO-QTT3 decreases up to $M=14$ and then increases to 0.0173 at $M=16$. Because $M=16$ is the first value at which the mode axes require no zero-padding, this increase could be attributed to the padding. 

\section{Conclusion}
\label{sec:conclusion}

We studied the compression of the sparsified time-dependent Fourier neural operator (STFNO)
for 3D extended-MHD data with three tensor-network models. STFNO-TT applies the TT decomposition of existing tensorized FNOs to the spectral weights of each STFNO block. The two proposed models use the QTT format: STFNO-QTT compresses the spectral weights with a QTT, and ST-NO-QTT replaces the spectral convolution of each block by a real-space kernel stored as a QTT. On
a 3D NIMROD simulation, all three models are substantially smaller than the uncompressed STFNO, and each offers a different balance between
accuracy and model size.

STFNO-TT is the most accurate model: averaged over \HLnseeds{} seeds and train/test splits, its
error is \TTvsSTFNOacc{} lower than that of the best uncompressed STFNO with \TTvsSTFNOcomp{}
fewer parameters, and its accuracy is robust to the random seed and improves systematically
with the rank, the width and the number of modes. STFNO-QTT is smaller still, with
49--85$\times$ fewer parameters than the uncompressed STFNO, and is more accurate than the
uncompressed STFNO at equal model size. ST-NO-QTT is the smallest model of the study: with 99K
parameters, about $400\times$ fewer than the uncompressed STFNO, it reaches an error comparable
to that of STFNO-QTT and about 19\% lower than the persistence error, and it shows that the QTT
format makes a real-space kernel with about $10^{14}$ entries trainable without a Fourier
transform. The smaller size of the two QTT-based models comes at the cost of a lower accuracy
than STFNO-TT, a higher sensitivity to the random seed and a longer training time per epoch. These differences reflect the data and the
formats (Section~\ref{sec:comparison}): the smooth fields favour the low-frequency spectral
prior, which ST-NO-QTT lacks; the QTT spends part of its rank on the structure within each axis;
and with only 128 training pairs, the low-rank constraint regularizes STFNO-TT.

The present study is limited to one-step prediction on a single simulation at one resolution,
with training and test snapshots interleaved in time. Future work will address the stability of
autoregressive rollouts, other resolutions and discharges in the transfer learning setting, as well as rank-adaptive formats that may close the accuracy gap
between the QTT and TT models.

\FloatBarrier
\section*{Acknowledgements}

This work was supported in part by the U.S. Department of Energy, Office of Science, Office of
Advanced Scientific Computing Research, Applied Mathematics Competitive Portfolios program under
Contract No.\ DE-AC02-05CH11231 at Lawrence Berkeley National Laboratory. This research was
performed under an appointment to the Minority Serving Institutions Internship Program (MSIIP)
administered by the Oak Ridge Institute for Science and Education (ORISE) for the National
Nuclear Security Administration (NNSA) and U.S. Department of Energy (DOE). ORISE is managed by
Oak Ridge Associated Universities (ORAU). All opinions expressed in this publication are those of
the authors and do not necessarily reflect the policies and views of NNSA, DOE, ORISE or ORAU.
This research used resources of the National Energy Research Scientific Computing Center
(NERSC), a U.S. Department of Energy Office of Science User Facility located at Lawrence
Berkeley National Laboratory, operated under Contract No.\ DE-AC02-05CH11231 using NERSC award ERCAP0035748.
We thank Carl Sovinec and Jacob King for carefully reading the manuscript and for their
corrections.

During the preparation of this manuscript, the authors used Claude Opus 5.5 (Anthropic) to support
figure preparation, consistency checks and manuscript revision. The authors reviewed, validated and
critically assessed all AI-assisted outputs and take full responsibility for the content of the
manuscript.

The authors declare no competing interests.

\section*{Data availability statement}

The data that support the findings of this study are openly available on Zenodo~\cite{nimrod3d_s32_data}.
They contain the 259 NIMROD snapshots of the 10 perturbed channels on the $32^3$ grid
(Section~\ref{sec:nimrod-physics}). The code that trains and evaluates all models is openly available at
\url{https://github.com/liuyangzhuan/STFNO}.

\end{document}